\documentclass[11pt]{article}
\usepackage[margin=1in]{geometry}
\usepackage[T1]{fontenc}
\usepackage{lmodern}
\usepackage{microtype}
\usepackage{amsmath,amssymb}
\usepackage{graphicx}
\usepackage{booktabs}
\usepackage{array}
\usepackage{xcolor}
\usepackage[numbers,sort&compress]{natbib}
\usepackage[hidelinks]{hyperref}
\usepackage{caption}
\usepackage{float}

\graphicspath{{figures/}}

\hypersetup{pdftitle={What Improves a Native Vector Illustration Generator? An Empirical Study of a Set-Flow Model Developed under 43 Blind Pairwise Tests},pdfauthor={Bo-Kai Liao}}

\newcommand{\vs}{\,:\,}

\title{What Improves a Native Vector Illustration Generator?\\[2pt]
\large An Empirical Study of a Set-Flow Model Developed under 43 Blind Pairwise Tests}

\author{Bo-Kai Liao*\\[3pt]
{\normalsize Department of Aquaculture, National Taiwan Ocean University, Keelung, Taiwan}\\[1pt]
{\normalsize \href{mailto:liaobk@email.ntou.edu.tw}{\texttt{liaobk@email.ntou.edu.tw}}}\\[1pt]
{\normalsize *Corresponding author}}
\date{}

\begin{document}
\maketitle

\begin{abstract}
We present DreamDraw v40, an open text-to-vector generator that produces layered, editable colour SVG illustrations natively: a
420M-parameter transformer generates an unordered set of path tokens by rectified flow, with no raster model, tracing or templates at
generation time. Its training data are flat illustrations drawn offline by an openly licensed raster teacher, then vectorized and filtered.
On MMSVG-Bench a vision-language judge finds 32\% of its drawings clear, against 15\% for OmniSVG-8B, a 20 times larger network ($p<.001$).
In a blind study with 12 independent raters and 200 prompts, raters who chose between the two systems took our drawing in 86--89\% of the
cases on illustrations, general prompts and everyday objects, and showed no clear preference on icons (54\%). We also report what improved
the model, based on 43 blind pairwise tests judged during development by one rater, the developer. Most gains came from the data: a better
teacher, the removal of poor sources (30\vs14) and pictures of concepts that had almost none (30\vs14 and 25\vs7 in the last two rounds).
A larger model paid off only after the data were cleaned, and a clean retrain beat a model continued across many data versions (30\vs12).
Descriptive captions kept long prompts clear (29\% vs.\ 18\%). A held-out loss resolved by noise level showed gains from longer training
that the average loss hid. Changes to the architecture, the loss terms and the path codec did not help, and automatic metrics were useful
for filtering data but not for choosing between models. Weights and inference code are public.
\end{abstract}

\begin{center}
Project page: \url{https://github.com/LBK888/DreamDraw}
\end{center}

\section{Introduction}

Scalable Vector Graphics (SVG) illustrations are resolution-independent, small and editable, yet most text-to-SVG
systems either optimize paths against a raster diffusion model at test
time~\citep{jain2023vectorfusion,xing2024svgdreamer,frans2022clipdraw}, or ask a large language or vision-language
model to write SVG code~\citep{rodriguez2025starvector,yang2025omnisvg,wang2025internsvg}. The first family needs
minutes of GPU optimization per image; the second needs billions of parameters and tends to produce simple icons. A
third family generates vector primitives natively with a dedicated generative
model~\citep{carlier2020deepsvg,wu2023iconshop,xing2024svgfusion,zhang2025style,zhou2026sketchflow}, but colour illustrations with
scenes remain difficult, mainly because large, permissively licensed, captioned vector illustration corpora do not
exist.

This paper presents DreamDraw v40, a native vector generator for coloured illustrations, and reports what improved it. During
development no candidate model replaced the current default without a blind pairwise test. The 43 recorded tests (4,924 judgements) compare
changes to the data, the captions, the model size, the training schedule and the sampler. Our contributions are:
\begin{itemize}
  \item An open native-vector system (Fig.~\ref{fig:arch}): an offline teacher-distillation data pipeline that records the origin of every
  training row, a path-token representation, a set-flow transformer with a learned path-count prior, and a sampler that picks among candidates.
  99.8\% of the training rows come from an Apache-2.0 teacher and the rest from 517 CC0 clip-art drawings.
  \item A comparison with open text-to-SVG systems on two prompt suites, and a blind study of DreamDraw v40 against OmniSVG-8B with
  independent raters, all 200 pairs of which are shown (Supplementary Fig.~\ref{fig:crowdpairs}).
  \item Findings on what improves such a generator: cleaner data, more capacity once the data are clean, retraining from scratch, pictures for
  concepts that have almost none, and descriptive captions.
  \item Two diagnostics: a paired held-out loss resolved by noise level, which ranks longer training runs as the blind tests do where
  the average loss looks flat, and a measure of how much the model uses the prompt midway through sampling, which separates concepts
  that succeed from those that fail.
\end{itemize}

\section{Related work}

\paragraph{Optimization-based text-to-SVG.} CLIPDraw~\citep{frans2022clipdraw} optimizes strokes against CLIP through
a differentiable rasterizer~\citep{li2020diffvg}; VectorFusion~\citep{jain2023vectorfusion} and
SVGDreamer~\citep{xing2024svgdreamer} use score distillation from raster diffusion models; LIVE~\citep{ma2022live}
vectorizes layer by layer; NeuralPath~\citep{zhang2024neuralpath} learns a path latent for optimization. These methods
can reach high quality but need minutes of GPU time per image.

\paragraph{Language-model SVG generation.} StarVector~\citep{rodriguez2025starvector}, OmniSVG~\citep{yang2025omnisvg}
and InternSVG~\citep{wang2025internsvg} generate SVG code or SVG tokens with multimodal language models of several
billion parameters; reinforcement learning with rendering rewards has been applied to such code
generators~\citep{rodriguez2025rlrf}. IconShop~\citep{wu2023iconshop} generates icon command sequences
autoregressively.

\paragraph{Native vector generative models.} DeepSVG~\citep{carlier2020deepsvg} introduced hierarchical latent models
for icons; SketchRNN~\citep{ha2018sketchrnn} and SketchFlow~\citep{zhou2026sketchflow} generate monochrome sketches;
SVGFusion~\citep{xing2024svgfusion} runs a diffusion transformer in a learned vector latent space. The work closest to
ours is that of \citet{zhang2025style}, who train a path-level diffusion transformer with CLIP text conditioning on black-and-white icons
with at most 32 paths and then distil styles into it from customized raster models. Path tokens, diffusion over them and CLIP conditioning
are therefore not new here. Our model differs in being permutation-equivariant over an unordered set of up to 256 path tokens whose number
is sampled first, in using a fixed PCA shape codec instead of a learned latent, in using rectified flow with set matching, and in its
training data: captioned colour illustrations distilled from a raster teacher rather than SVG files collected from the web.

\paragraph{Flow matching and set generation.} We use rectified flow~\citep{liu2023rectified,lipman2023flow} with
logit-normal time sampling~\citep{esser2024sd3}, minibatch couplings~\citep{tong2024otcfm,pooladian2023multisample}
realized by Hungarian matching~\citep{kuhn1955hungarian} between noise and data tokens, a DiT-style
transformer~\citep{peebles2023dit} with adaLN-single conditioning~\citep{chen2024pixart}, permutation equivariance as
in set models~\citep{zaheer2017deepsets,lee2019settransformer}, and classifier-free guidance~\citep{ho2022cfg}.

\paragraph{Evaluating SVG generation.} CLIPScore~\citep{hessel2021clipscore} is the most common automatic metric, but
SVG-Score~\citep{svgscore2026} and SVGFaith~\citep{svgfaith2026} show that CLIP-style metrics are insensitive to colour,
count, spatial relations and attribute binding. Judges based on vision-language models (VLMs)~\citep{zheng2023judge} are increasingly used. Our tests add
a view from development: how often a decision guided by metrics would have been wrong.

\section{Training data}
\label{sec:data}

\begin{figure}[t]
  \centering
  \includegraphics[width=\linewidth]{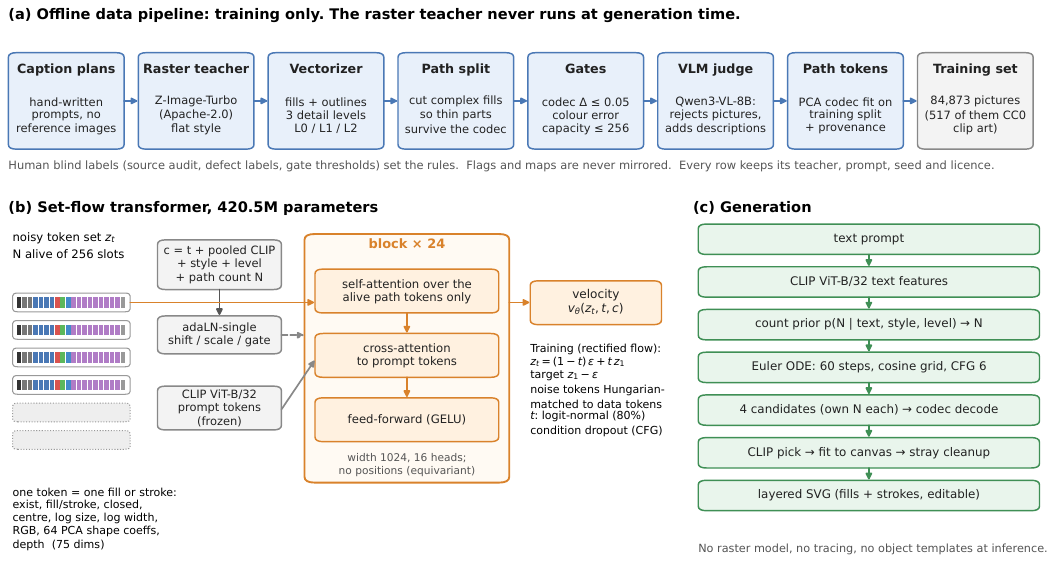}
  \caption{System overview. (a) The offline data pipeline. The raster teacher is used only here. (b) The set-flow transformer predicts a
  velocity for every alive path token. (c) Generation: the path count $N$ is sampled first, then four candidates are integrated and
  CLIP picks one.}
  \label{fig:arch}
\end{figure}

\paragraph{Teacher distillation.} Captioned, permissively licensed colour vector illustrations are scarce, so we draw flat illustrations with
a raster teacher and vectorize them offline. The teacher is Z-Image-Turbo~\citep{zimage2025} (Apache-2.0) at 768\,px with a flat-colour style
prompt. The prompts come from hand-written concept plans (objects, animals, places, objects in settings, people, culture, food, school
subjects and trades); no reference images are used.

\begin{figure}[t]
  \centering
  \includegraphics[width=0.7\linewidth]{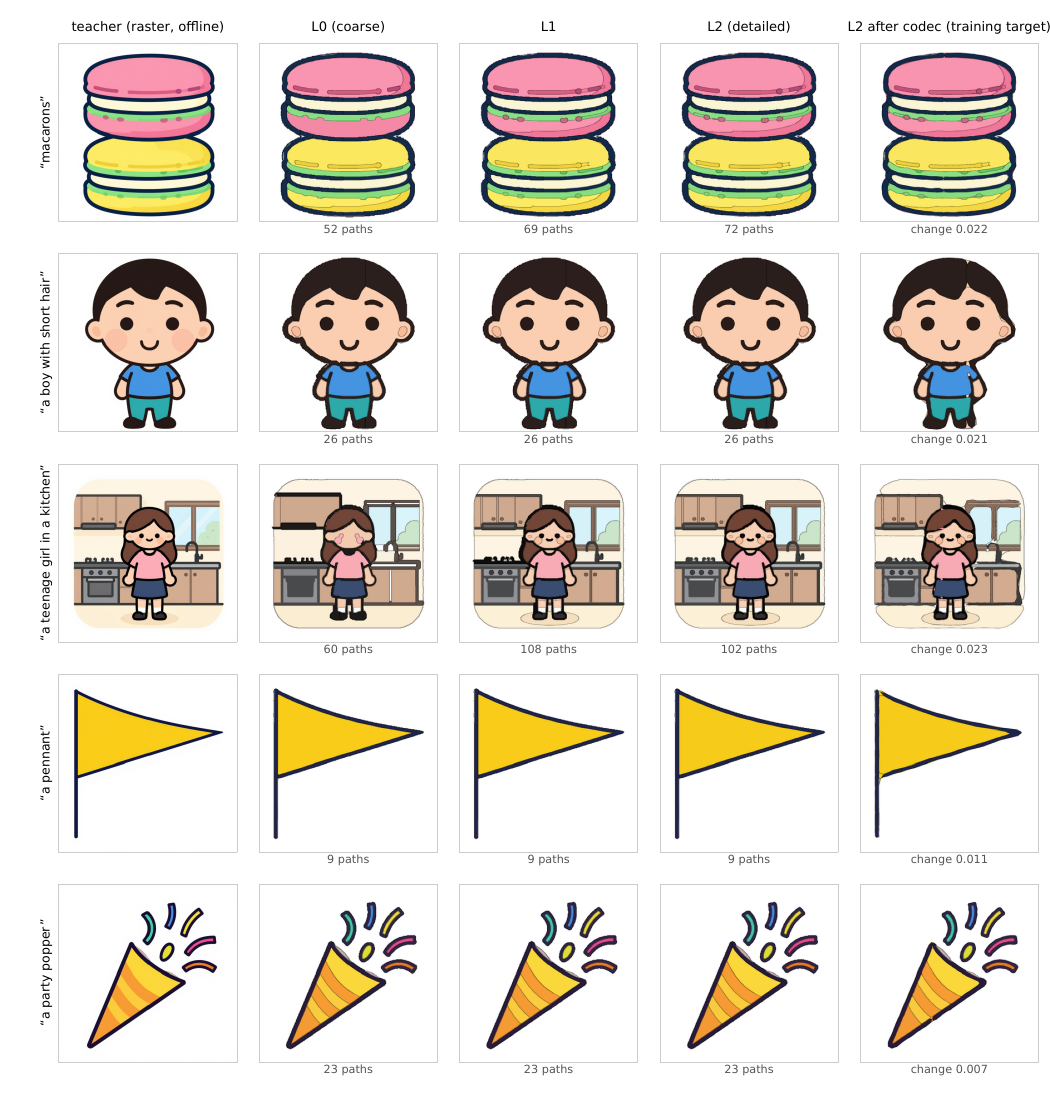}
  \caption{The data pipeline on real training pictures (the first kept picture of five caption groups). From left: the raster
  teacher, the vectorized drawing at three detail levels with path counts, and the L2 drawing after the 64-point shape codec, which is what the
  model learns; the number under it is the share of pixels the codec changes.}
  \label{fig:pipeline}
\end{figure}

\paragraph{Vectorization and gates.} A background model separates the foreground, and VTracer~\citep{vtracer} traces colour regions at three
detail levels (L0 coarse, L1, L2 detailed); outer outlines become separate ring paths (Fig.~\ref{fig:pipeline}). Complex fills are split into
simpler paths so that thin parts survive the shape codec. A drawing is kept only if encoding and decoding visibly change at most 5\% of its
pixels, its colour error is small, it fits the 256-path capacity, and a Qwen3-VL-8B judge~\citep{qwen3vl2025} can name the subject or confirm
the caption. The thresholds were set against blind human labels. Flags and maps are never mirrored, and pictures of people pass a content
screen.

\paragraph{Captions.} Every picture has a short title such as ``a soupspoon''. Qwen3-VL-8B also looked at each vector drawing and wrote
one phrase about its visible parts, their number and their relative places: ``a soupspoon, with a rounded bowl above a slender handle
connected by a narrow stem''. After filtering, 80,817 of the 84,873 pictures have such a phrase. The long caption is added beside the short one
and shares its sampling weight, so the titles that users type are still trained.

\paragraph{Size and provenance.} The training split has 84,873 pictures in 265,580 rows (picture $\times$ detail level), and 151,427 more
rows repeat a drawing with its long caption. Every row records the teacher, prompt, seed, vectorizer version and licence. 517 reviewed CC0
drawings come from Openclipart~\citep{openclipart}; everything else (99.8\% of the rows) comes from the teacher. Held-out captions are
excluded entirely from training.

\section{Model}
\label{sec:system}

\subsection{Path tokens}
An illustration is a set of at most 256 paths. Each path is either a filled region or a stroke and becomes one
75-dimensional token: an existence flag, fill/stroke kind, a closed flag, centre $(c_x,c_y)$, log scale, log stroke
width, RGB colour, 64 shape coefficients and a depth value. The outline of a path is resampled to 64 points at equal arc
length in a local frame (centred and scaled) and projected onto a PCA basis; closed and open paths have separate
bases, fitted on the training split only. Draw order is recovered from the depth value.

\subsection{Set-flow transformer}
The generator is a transformer over the token set without positional embeddings, so it is equivariant to permutations
of the tokens (Fig.~\ref{fig:arch}b). Each of the 24 blocks (width 1024, 16 heads; 420.5M parameters in total) applies
masked self-attention over the $N$ alive tokens, cross-attention to the frozen CLIP ViT-B/32~\citep{radford2021clip}
token sequence of the prompt, and a GELU feed-forward layer. A conditioning vector (time, pooled CLIP
text feature, style, detail level and path count) modulates every block through
adaLN-single~\citep{chen2024pixart}. For a data set $z_1$ with $N$ alive tokens we draw Gaussian noise tokens $\epsilon$,
match them to data tokens by Hungarian assignment on token distance, and set $z_t=(1-t)\,\epsilon+t\,z_1$; the network
regresses the velocity $z_1-\epsilon$. Text, style and detail level are dropped with probability 0.1, 0.3 and 0.5 for
classifier-free guidance.

\subsection{Training}
\label{sec:training}
We name development versions by a number and a size: M has 55M and L 420M parameters. The base model, v32c-L, was trained from
scratch for 100k steps (batch 144, AdamW, peak learning rate $10^{-4}$ with warm-up and cosine decay to $10^{-5}$, weight decay 0.03, EMA
weights) at about one second per step on a single GPU (an A100, then an RTX 5090). DreamDraw v40 continues it through seven fine-tuning stages (120k steps in total) on data extended
by the additions of Sec.~\ref{sec:topup} and, in the last stage, by the long captions. Time is sampled from a logit-normal
distribution for 80\% of a batch and uniformly otherwise; in the last four stages 30\% of each batch draws $t$ from $[0.8,1]$, and in the last two another 10\% from
$[0,0.1]$ (Sec.~\ref{sec:ruler}). The model that v40 was fine-tuned from is called v37-LE below.

\subsection{Sampling}
\label{sec:sampling}
A small categorical network first predicts the number of paths $N$ from the prompt and the detail level, so that ``a doodle of a fish'' gets 7
paths and a long scene prompt about 80. The ODE is then integrated with 60 Euler steps on a cosine time grid and guidance scale 6. Four
candidates, each with its own $N$, are rendered, and CLIP picks one. If the picked drawing extends beyond the canvas, all of its paths are
scaled and shifted together to fit (framing), and isolated specks are removed. Framing cut the share of drawings that touch the edge
from 92\% to 27\% on a set of 48 scenes and close-ups, with no visible harm in a blind test.

\section{Experiments}
\label{sec:bench}

\subsection{Setup}
\label{sec:protocol}

\paragraph{Prompt suites.} \emph{Studio58} contains 58 prompts (40 classic subjects and 18 subjects that were hard for an early version) with
three seeds each. It was assembled by us from subjects of the kind our data cover, so it favours our system. \emph{MMSVG-Bench}~\citep{yang2025omnisvg}
contributes its 300 text-to-SVG prompts, 150 for icons and 150 for illustrations. All SVGs are rendered with resvg~\citep{resvg}, and
invalid SVGs count as failures.

\paragraph{VLM judge.} Qwen3-VL-8B names each image without seeing the prompt and rates its clarity from 1 to 5. A drawing is \emph{named} if
the answer matches the intended subject and \emph{clear} if it is also rated at least 3.5. On images that the developer had judged blind,
the two agreed on 90\% (Cohen's $\kappa=0.61$). For development we also use a hard set of 300 images, stratified by the number of training
pictures of the concept, and a set of 304 animal images.

\paragraph{Systems.} We compare with OmniSVG1.1 (8B and 4B)~\citep{yang2025omnisvg}, SketchFlow~\citep{zhou2026sketchflow} and
Qwen2.5-7B~\citep{qwen25} prompted to write SVG code, each with its own default settings. Two offline references show what the data pipeline itself reaches: the raster teacher, and
the teacher followed by our vectorizer.

\subsection{Comparison with open systems}

\begin{table}[t]
  \centering\small
  \caption{Share of drawings that the VLM judge finds clear, in \% (brackets: Wilson 95\% intervals). Studio58: 58 prompts with three seeds;
  MMSVG-Bench: 150 icon and 150 illustration prompts. KB: median gzip size on studio58. The two rows in italics are offline references that
  run a raster model. Table~\ref{tab:benchfull} gives all measures.}
  \label{tab:bench}
  \begin{tabular}{@{}lrllrrr@{}}
    \toprule
    & & & \multicolumn{3}{c}{MMSVG-Bench} & \\
    \cmidrule(lr){4-6}
    System & Params & Studio58 & All & Icons & Illustr. & KB \\
    \midrule
\textbf{DreamDraw v40 (ours)} & 420M & 85.6 [80, 90] & 32.0 [27, 38] & 30.0 & 34.0 & 107.0 \\
OmniSVG1.1-8B & 8.6B & 17.8 [13, 24] & 14.7 [11, 19] & 26.7 & 2.7 & 0.7 \\
OmniSVG1.1-4B & 3.8B & 14.9 [10, 21] & 11.3 [8, 15] & 22.7 & 0.0 & 0.5 \\
SketchFlow & 140M & 10.9 [7, 16] & 5.3 [3, 8] & 8.0 & 2.7 & 7.4 \\
Qwen2.5-7B writes SVG & 7.6B & 5.7 [3, 10] & 2.7 [1, 5] & 3.3 & 2.0 & 0.3 \\
\midrule
\textit{Z-Image + our vectorizer} & 6B & 91.4 [86, 95] & 70.3 [65, 75] & 73.3 & 67.3 & 86.9 \\
\textit{Z-Image raster} & 6B & 96.6 [93, 98] & 90.3 [86, 93] & 88.7 & 92.0 & -- \\
    \bottomrule
  \end{tabular}
\end{table}

\begin{figure}[t]
  \centering
  \includegraphics[width=\linewidth]{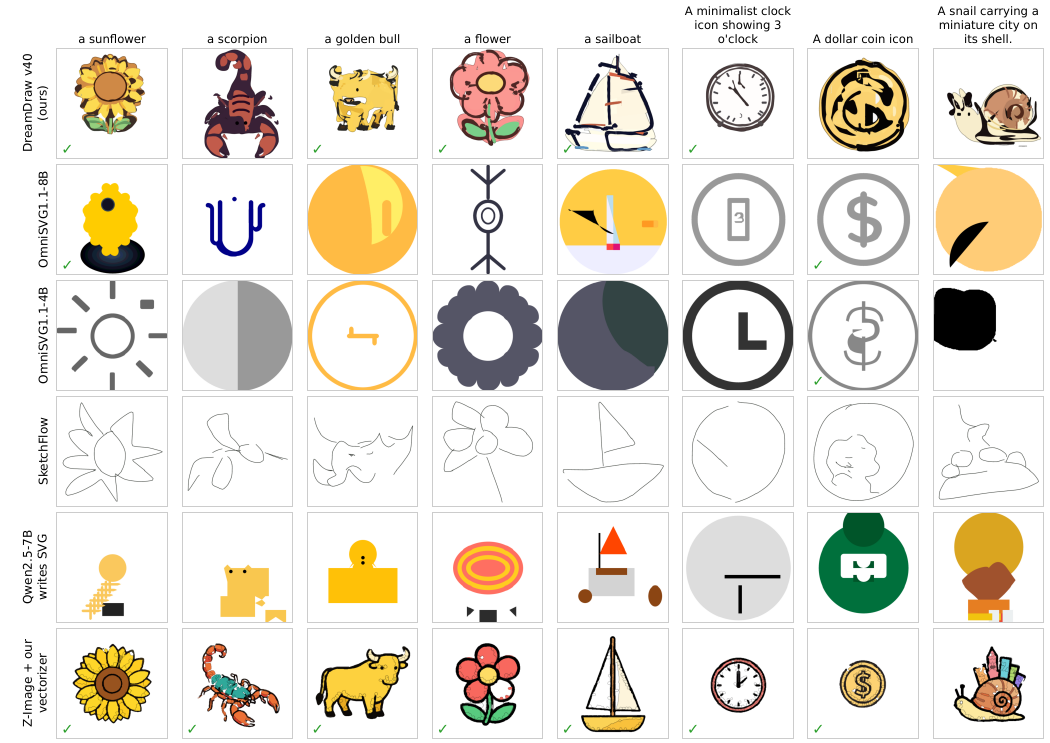}
  \caption{Outputs for prompts chosen by a fixed rule (studio58 prompts 1, 13, 25, 37, 49; MMSVG-Bench prompts 1, 101,
  201). \checkmark: judged clear. The last row is the offline reference.}
  \label{fig:benchsamples}
\end{figure}

DreamDraw v40 leads every open system we tested on both suites (Table~\ref{tab:bench}, Fig.~\ref{fig:benchsamples}). On MMSVG-Bench its drawings are clear for
32.0\% of the prompts against 14.7\% for OmniSVG-8B; 82 prompts are drawn clearly only by our model and 30 only by OmniSVG-8B ($p<.001$). The lead
comes from the illustration prompts (34.0\% vs.\ 2.7\%; 49\vs2, $p<.001$). On icons there is no clear difference (30.0\% vs.\ 26.7\%; 33\vs28,
$p=.61$), and the icons that only OmniSVG-8B draws clearly are mostly symbols with exact geometry, such as a Wi-Fi sign or a battery. An
independent evaluation also finds that OmniSVG falls off with the complexity of the prompt~\citep{svgscore2026}.

Our generator is about 20 times smaller: 420M parameters, or 572M with the frozen CLIP model, against 8.6B. Its files are larger (median 107\,KB against 0.7\,KB after gzip) because a drawing consists of many flat-coloured paths rather than a few primitives. The teacher followed by our vectorizer reaches
91.4\% and 70.3\%, so the generator recovers only part of what its training data show. Two conditions favour us here: our sampler picks
one of four candidates whereas OmniSVG keeps its first valid drawing, and all verdicts come from one VLM. The next study removes both.

\subsection{Blind study with independent raters}
\label{sec:crowd}

\paragraph{Design.} We compared DreamDraw v40 with OmniSVG-8B, the strongest external system on MMSVG-Bench, on 200 prompts: 50 icon and 34
illustration prompts drawn at random from MMSVG-Bench, 36 PartiPrompts~\citep{yu2022parti} drawn at random from nine categories, and the names of all 80
object classes of COCO~\citep{lin2014coco}, such as ``a fork''. Ambiguous prompts and the PartiPrompts category of specific places and products
were left out. Both systems drew four candidates per prompt, and the same CLIP rule picked one. An anonymous web page
showed the prompt (in Chinese, with the English below it) and the two drawings, and offered \emph{A}, \emph{B}, \emph{about the same} and
\emph{neither}. The order of the prompts and the sides were random for every rater, and neither system was named. Ten more questions checked
attention. The hypotheses, exclusion rules, analysis and stopping rule were fixed before the first vote: we expected no clear difference on
icons and a preference for our drawings on the other three sets.

\paragraph{Raters.} Thirteen people recruited by the author took part. One passed only three of the ten attention checks and was
excluded by the rule fixed in advance. The other twelve gave 1,857 answers, 9 to 11 per prompt; nine of them finished all questions.

\begin{table}[t]
  \centering\scriptsize\setlength{\tabcolsep}{5pt}
  \caption{Blind study with 12 independent raters: DreamDraw v40 against OmniSVG-8B. Share: answers for our drawing among the answers that
  chose one of the two, in \%, with a 95\% interval from resampling raters and prompts together (5,000 resamples). $p$: the same resampling,
  two-sided against 50\%, Holm-corrected over the four sets. Same / neither: \% of all answers. Majority: prompts on which more raters chose
  ours\vs{}OmniSVG's drawing.}
  \label{tab:crowd}
  \begin{tabular}{@{}lrrrlrrrr@{}}
    \toprule
    Prompt set & Prompts & Answers & Ours\vs{}OmniSVG & Share for ours & $p$ & Same & Neither & Majority \\
    \midrule
MMSVG-Bench icons & 50 & 468 & 187\vs157 & 54.4 [39.5, 69.3] & .573 & 9.4 & 17.1 & 24\vs24 \\
MMSVG-Bench illustrations & 34 & 317 & 204\vs29 & 87.6 [76.7, 95.9] & .002 & 2.8 & 23.7 & 29\vs2 \\
PartiPrompts & 36 & 334 & 229\vs36 & 86.4 [74.9, 95.3] & .002 & 3.3 & 17.4 & 32\vs4 \\
COCO objects & 80 & 738 & 579\vs68 & 89.5 [81.1, 95.9] & .002 & 8.1 & 4.2 & 70\vs9 \\
\midrule
All prompts & 200 & 1,857 & 1,199\vs290 & 80.5 [73.3, 87.4] & -- & 6.7 & 13.1 & 155\vs39 \\
    \bottomrule
  \end{tabular}
\end{table}

\begin{figure}[t]
  \centering
  \includegraphics[width=\linewidth]{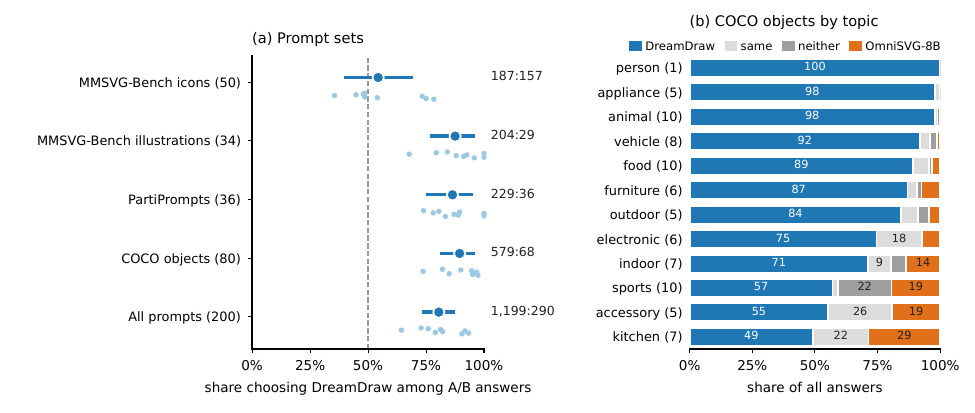}
  \caption{Blind study with independent raters. (a) Share of raters' choices that went to our drawing, with 95\% intervals and the counts
  ours\vs{}OmniSVG-8B; small dots are the nine raters who finished. (b) All answers on the COCO objects by COCO supercategory (number of
  objects in brackets). Supplementary Fig.~\ref{fig:crowdpairs} shows every pair with its votes.}
  \label{fig:crowd}
\end{figure}

\paragraph{Results.} All four expectations held (Table~\ref{tab:crowd}, Fig.~\ref{fig:crowd}). When raters chose one of the two drawings, they
chose ours in 87.6\% of the cases on illustrations, 86.4\% on PartiPrompts and 89.5\% on COCO objects (each $p=.002$). On icons
the share was 54.4\% [39.5, 69.3], which shows no clear difference but does not prove that the systems are equal. By topic, animals (90\vs0),
appliances (47\vs0) and vehicles (68\vs1) went almost entirely to our drawings. The 15 of 150 prompts we lost outside the icon set are mostly
thin objects and exact shapes, such as a baseball bat (0\vs10), a fork (1\vs8) and a circle (0\vs7). Being preferred is not the same as being good:
\emph{neither} made up 24\% of the answers on illustrations and 17\% on PartiPrompts, against 4\% on COCO objects.

Two raters who both chose a drawing chose the same one in 88\% of the cases. The VLM judge and the raters' majority agreed on 87\% of the 94
prompts where both had a preference. The conclusions do not change if only the nine complete raters are used, if the excluded rater is kept, or
if the COCO set is left out (73.6\% [64.4, 82.7] on the other 120 prompts; Supplementary Sec.~\ref{sec:suppcrowd}).

\subsection{Range of output quality}
\label{sec:qual}

\begin{figure}[t]
  \centering
  \includegraphics[width=\linewidth]{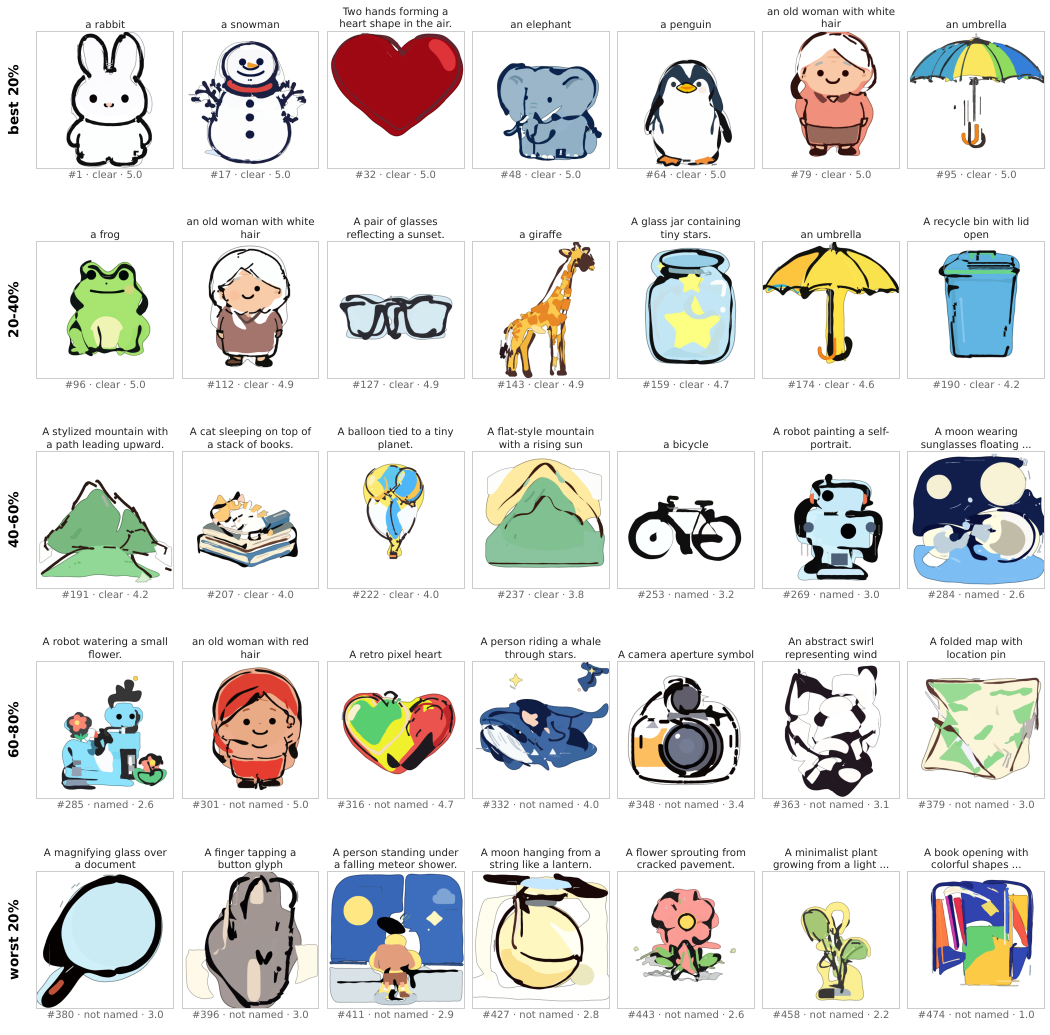}
  \caption{Outputs of DreamDraw v40 from best to worst. All 474 benchmark images are ranked by the VLM judge and split into five
  bands; each row shows seven evenly spaced ranks from one band (rank, verdict and clarity under each image). No
  image was chosen by hand.}
  \label{fig:gallery}
\end{figure}

Figure~\ref{fig:gallery} shows outputs from best to worst without selection by us: all 474 benchmark images were ranked by the VLM judge, and
each row shows evenly spaced ranks of one fifth. 245 images (52\%) are clear. Single objects, animals, people and simple icons dominate the
top. Typical defects are thin parts in loose pieces and missing secondary content, and the lowest fifth holds mostly prompts that describe a
relation, an action or a transformation, such as a moon hanging from a string.

\section{What improved the model}
\label{sec:findings}

\begin{figure}[t]
  \centering
  \includegraphics[width=\linewidth]{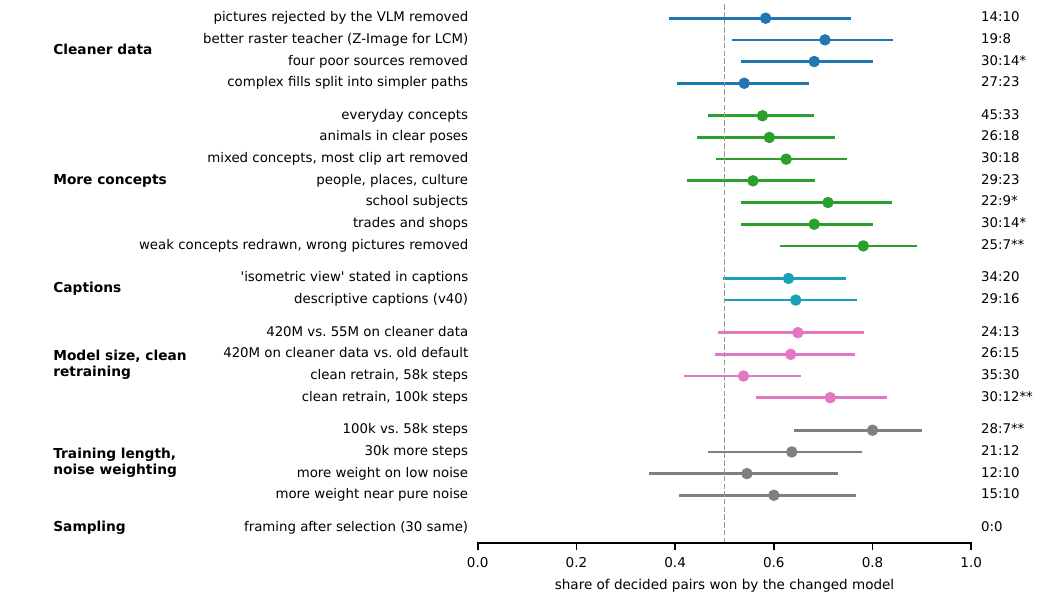}
  \caption{The 22 blind tests that led to an adopted change, by kind of change: share of decided pairs won by the changed model with Wilson
  95\% intervals, and wins\vs losses (* $p<.05$, ** $p<.01$, two-sided sign test). The other 21 tests are listed in Supplementary
  Table~\ref{tab:history}.}
  \label{fig:adopted}
\end{figure}

A blind test compares a candidate with the current default on a fixed set of 48 to 200 prompts, typically 40 objects, 40 scenes and recently
added topics. A page shows the two outputs with random sides and a hidden key and offers \emph{left}, \emph{right}, \emph{same} and
\emph{neither}; every test uses new seeds. The rater is the developer. We report wins on decided pairs with a
two-sided sign test and do not correct for multiple comparisons. Few tests are significant on their own, so we rely on patterns across
tests (Fig.~\ref{fig:adopted}).

\subsection{Cleaner training data}
\label{sec:findings-data}

\begin{figure}[t]
  \centering
  \includegraphics[width=\linewidth]{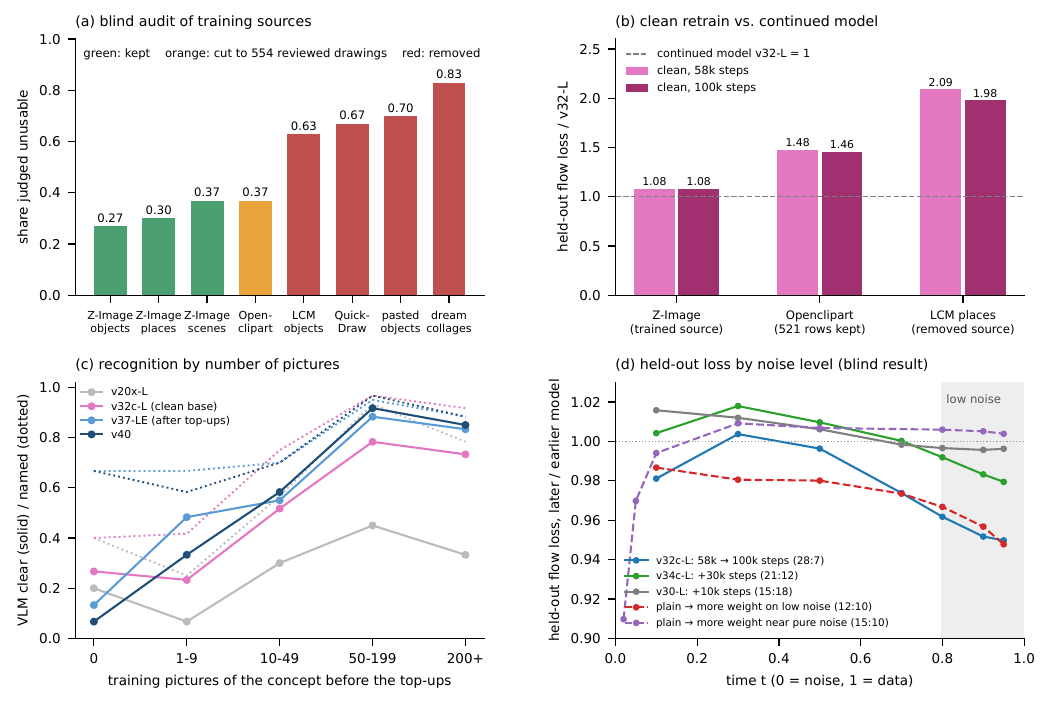}
  \caption{(a) Share of training pictures judged unusable, 30 per source. (b) Held-out flow loss of the clean retrain relative to the
  model it replaced, by data source. (c) Share of images the VLM judge finds clear (solid) or names (dotted) on the hard set, by
  the number of training pictures the concept had before the top-ups (15 images for concepts with none, 60 in each other group). (d) Paired
  held-out loss of the later model divided by that of the earlier one at fixed times; blind results in brackets. Dashed: the
  change was a time weighting of the loss.}
  \label{fig:findings}
\end{figure}

A blind audit of 30 training pictures per source found 27--37\% unusable pictures in the Z-Image sources, but 63--83\% in pictures from an
earlier teacher (LCM-Dreamshaper~\citep{luo2023lcm}), QuickDraw doodles~\citep{quickdraw}, objects pasted into scenes and collages
(Fig.~\ref{fig:findings}a). Replacing the teacher won 23\vs1 when the rater compared teacher pictures and 19\vs8 ($p=.052$) when the retrained models were compared. Removing the four
poor sources won 30\vs14 ($p=.023$), although it took away more than half of the sampling weight, and a recurring artefact copied from the
collages disappeared. Splitting complex fills into simpler paths let legs, tails and tentacles survive the codec: the share of animal
drawings that pass the codec gate rose from 56\% to 100\%, and VLM clarity on animals from 64\% to 79\% ($p=.001$).

\subsection{Model size and clean retraining}
\label{sec:lineage}

Capacity helped only on clean data. A 7.6 times larger model tied with the small one on the uncurated data (24\vs24) but won 24\vs13 on the
cleaner data and 26\vs15 against the previous default, in line with data-centric findings for
image--text and language models~\citep{gadre2023datacomp,zhou2023lima}.

Up to v32-L every model continued the previous one, so the default inherited weights trained on data that had since been removed. We refitted the
codec and trained v32c-L from scratch on the clean data only. Its held-out loss was 8\% higher than that of v32-L on pictures of the current
teacher, but 1.5 times higher on Openclipart and 2.0 times higher on LCM places (Fig.~\ref{fig:findings}b): the continued model still
remembered sources that had been removed several versions earlier. The clean model nevertheless drew better. It won 30\vs12 ($p=.008$), and VLM
clarity rose from 46.3\% to 54.3\% on the hard set ($p=.004$) and from 82.9\% to 96.7\% on animals. Every later model continues it.

\subsection{Pictures for missing concepts}
\label{sec:topup}

An audit of the clean data found few people, few indoor and street scenes, almost no flags and no items of Chinese festivals. In four rounds of top-ups
the teacher drew missing concepts, and the model was fine-tuned for 10k to 20k steps on the extended data (Table~\ref{tab:topup}). Every
round won more decided pairs than it lost, three of them significantly, and the wins came from the new topics while older prompts did not change
significantly. Over the four rounds and the training changes of Sec.~\ref{sec:ruler}, VLM clarity on the hard set rose from 54.3\% to 65.3\%, and
on MMSVG-Bench it rose from 17.3\% for v32c-L to 32.0\% for v40.

\begin{table}[t]
  \centering\small\setlength{\tabcolsep}{5pt}
  \caption{Four rounds of top-ups: pictures added, blind result overall and on the new topics, and $p$ of the overall result.}
  \label{tab:topup}
  \begin{tabular}{@{}llrrrr@{}}
    \toprule
    Model & Main topics & Pictures & All pairs & New topics & $p$ \\
    \midrule
    v33c-L & people, places, flags, festivals, food & 2,104 & 29\vs23 & 21\vs10 & .49 \\
    v34c-L & school subjects & about 2,500 & 22\vs9 & 16\vs7 & .029 \\
    v36-L & trades, shops, school subjects & about 7,800 & 30\vs14 & 19\vs7 & .023 \\
    v37-L & weak concepts redrawn; 430 wrong pictures removed & about 7,100 & 25\vs7 & 23\vs3 & .002 \\
    \bottomrule
  \end{tabular}
\end{table}

The first few pictures matter most. In the v36 round, naming rose by 10 points for concepts that had at most four pictures before and
did not change for concepts with five or more, and the gain did not grow with the number of new pictures. In an earlier round, 938
everyday concepts with a median of two pictures of the subject did not win (22\vs25), but the same concepts with more pictures per subject did (45\vs33). Across versions,
concepts with 1--9 pictures were named in 25--45\% of the images up to v33c-L and in 48--67\% by later versions, against 93--97\% for concepts
with 50--199 pictures (Fig.~\ref{fig:findings}c).

\subsection{Captions that say what a picture shows}
\label{sec:release}

Captions decide which part of the data a prompt retrieves. Most place pictures of the teacher were isometric dioramas, but their captions did
not say so. Adding ``isometric view'' to those captions won 34\vs20 ($p=.076$), and 15\vs2 on a targeted set ($p=.002$).

The last round before v40 added the long captions of Sec.~\ref{sec:data}. The idea follows PenGPT~\citep{greydanus2026pengpt}, a sketch
generator that lost most of its accuracy on descriptive prompts when descriptive captions were left out of its training. With the same
pictures, the long captions raised the clear rate on 120 unseen descriptive prompts from 17.7\% to 29.0\% (+11.3 points, 95\% interval 6.9 to
15.8). In the blind test v40 beat its parent v37-LE 14\vs3 on long prompts ($p=.013$) and tied on short ones (15\vs13). The captions keep long
prompts clear but do not make them exact: the share of drawings that show everything in the sentence did not change (Supplementary Table~\ref{tab:release}).

\subsection{Reading and weighting the loss by noise level}
\label{sec:ruler}

The average held-out loss was a poor guide. Between 58k and 100k steps of the base model it stayed flat ($-0.3\%$), while the blind test favoured the
longer run 28\vs7 ($p<.001$). We therefore compare two models on the same held-out drawings (about 6,600), the same noise and the same fixed
times $t$. Longer training lowers the loss at late $t$ (low noise), where details are placed, and leaves it flat or slightly worse at early $t$, so the
average hides the gain (Fig.~\ref{fig:findings}d). Over $t\geq 0.8$ the three pairs of continued training rank as their blind tests do: loss
ratios 0.953 (28\vs7), 0.984 (21\vs12) and 0.996 (15\vs18).

The same comparison showed where training was short. The default time distribution puts only about 3\% of the samples at $t\leq 0.1$, where the
sampler spends 17 of its 60 steps. Drawing 10\% of each batch from this range won 15\vs10 overall and 8\vs0 on the older prompts ($p=.008$), with
fewer dark specks: stray pieces before cleanup fell from 28.7 to 18.0 per drawing on the new topics. Drawing 30\% from $t\geq 0.8$ lowered the late loss by 4.5\% and raised VLM
clarity on new topics from 17.1\% to 26.8\%, but the blind test was a tie (12\vs10, 111 same). A lower loss at the very times that are
being re-weighted thus overstates the visible gain.

\subsection{What did not help}
\label{sec:negatives}

None of the changes to the architecture or the loss terms that we tested was adopted: a contact loss with self-conditioning lost 14\vs27 and a looped transformer
core 16\vs28. A path codec with four times as many points reconstructed drawings better but lost all five of its tests
(e.g.\ 4\vs44); an ablation with old and new vectorizer showed that the codec was the cause: with finer shapes to predict, the model also got colours and path kinds wrong more often. Autoguidance, other text encoders and corrections on the frozen model brought no measurable gain
(Supplementary Table~\ref{tab:negatives}).

Automatic metrics would have misled several of these decisions. In seven of ten documented disagreements a fragmentation, VLM or loss score improved
while the blind test showed no gain or a loss (Supplementary Table~\ref{tab:metrics}). The VLM judge is dependable as a filter: when it could
not name a picture, the rater could not either (20 of 20). We therefore use it to reject training pictures and to compare systems that
differ widely, but not to choose between similar models.

\subsection{Where the remaining failures arise}
\label{sec:diagnosis}

\begin{figure}[t]
  \centering
  \includegraphics[width=\linewidth]{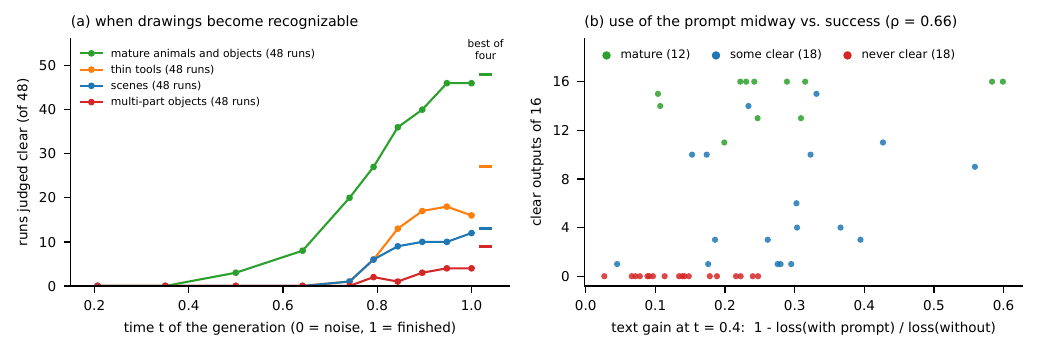}
  \caption{Failures of v37-LE, the parent of v40. (a) Runs whose clean estimate the VLM judge finds clear at ten points during generation, for 12
  prompts $\times$ 4 seeds per type; ticks at the right: at least one of the four candidates is clear at the end. (b) Text gain of each concept at $t=0.4$ against
  its number of clear outputs; $\rho$ is over the 36 concepts that are not mature.}
  \label{fig:diagnosis}
\end{figure}

Failures are decided early. In 192 generations, \emph{mature} subjects, which the model has long drawn well, become recognizable from $t\approx 0.5$ and the others only after
$t\approx 0.75$, and 105 of the 114 failed runs are not recognizable at any point (Fig.~\ref{fig:diagnosis}a). They are wrong or missing subjects, not good drawings spoiled in the last steps.

What separates success from failure is how much the model uses the prompt while the layout is being settled. We define the \emph{text gain} of a
concept as one minus the ratio of the loss with its caption to the loss with an empty caption. Among 36 hard concepts the number of
training pictures (6 to 69) does not predict success ($\rho=.08$), but the text gain at $t=0.4$ does ($\rho=.66$, $p<.001$; Fig.~\ref{fig:diagnosis}b). It is .29 for mature
concepts and .14 for concepts that never came out clear. Of the 18 concepts in the last group, seven had unclear teacher drawings, six had been
trained for only 20k steps, and five are thin tools that the model follows but cannot draw precisely. They call for better
teacher prompts, longer training and a better representation of thin parts, respectively.

\section{Limitations}
\label{sec:limits}

All 43 development tests were judged by one person, who also built the models. Blinding limits this bias but does not remove it. The raters of Sec.~\ref{sec:crowd} were recruited by the author rather than
sampled, and the two systems have visibly different styles. We did not compare with commercial systems, which lead every open model in an independent
evaluation~\citep{svgscore2026}.

The model is bounded by its teacher and vectorizer. It is weak at symbols with exact geometry, thin tools, exact counts and spatial relations, and
small paths that should touch can drift apart. Generation took 39\,s at the median
with 8 threads on a desktop CPU (Intel Core Ultra 7 265KF).

\section{Data, licences and availability}

The teacher and the language models used offline (Qwen2.5-7B, Qwen3-VL-8B) are released under Apache-2.0, CLIP ViT-B/32 under MIT, and the Openclipart
drawings are CC0. Apart from the Openclipart drawings, no illustrations from the web and no artists' styles were used, and people are drawn generically from attribute prompts.
Some countries restrict commercial use of their flag, which deployers should check. MMSVG-Bench prompts, listed under CC BY-NC-SA 4.0 in the OmniSVG
repository, are used for evaluation only; some of them appear in the figures and in the rater study. The COCO class names (CC BY 4.0) and
PartiPrompts (Apache-2.0) may be redistributed.

Taking part in the rater study was voluntary and anonymous. The start page stated the purpose, what is recorded and that anonymous answers may be published;
pressing \emph{Start} gave consent. No identities, accounts or contact details were asked for.

The inference code with a local studio is released on the project page and the weights of DreamDraw v40 on the Hugging Face Hub
(\url{https://huggingface.co/leobk/DreamDraw}), both under CC BY 4.0.

\section{Conclusion}

DreamDraw v40 shows that a small native vector model, trained only on openly licensed data that are almost entirely distilled from a raster teacher, can draw illustrations and everyday objects
that independent raters clearly prefer to those of a 20 times larger language-model generator; on icons we found no clear difference. The blind tests
behind it point to the data as the main lever: a better teacher, the removal of poor sources, a clean start, a few good pictures of each missing concept and captions that
say what a picture shows. A loss read by noise level tracked longer training better than its average, and the use of the prompt midway through sampling told
failing concepts from successful ones. The next steps follow from the remaining failures: thin parts, exact geometry and relations between objects.

\section{Acknowledgements}

We thank the Center for Teaching and Learning of National Taiwan Ocean University for the computing resources used to train the models. This work was
supported by the National Science and Technology Council, Taiwan (grants \mbox{NSTC 114-2320-B-019-008-MY2} and \mbox{NSTC 111-2313-B-019-005-MY3}), and by the Ministry
of Education, Taiwan, through the 2025 Program for Advancing Key Talent in Smart Innovation (Type A, ``Smart Internet of Things Micro-Program''). We are
grateful to the anonymous independent raters who took part in the blind study.

Claude (Anthropic) was used to assist with programming, data analysis, and drafting and editing the manuscript. The author directed the work and takes full
responsibility for its content.

\bibliographystyle{plainnat}
\bibliography{refs}

\begin{thebibliography}{50}
\providecommand{\natexlab}[1]{#1}
\providecommand{\url}[1]{\texttt{#1}}
\expandafter\ifx\csname urlstyle\endcsname\relax
  \providecommand{\doi}[1]{doi: #1}\else
  \providecommand{\doi}{doi: \begingroup \urlstyle{rm}\Url}\fi

\bibitem[Carlier et~al.(2020)Carlier, Danelljan, Alahi, and
  Timofte]{carlier2020deepsvg}
Alexandre Carlier, Martin Danelljan, Alexandre Alahi, and Radu Timofte.
\newblock {DeepSVG}: A hierarchical generative network for vector graphics
  animation.
\newblock In \emph{Advances in Neural Information Processing Systems}, 2020.

\bibitem[Chen et~al.(2024)Chen, Yu, Ge, Yao, Xie, Wu, Wang, Kwok, Luo, Lu, and
  Li]{chen2024pixart}
Junsong Chen, Jincheng Yu, Chongjian Ge, Lewei Yao, Enze Xie, Yue Wu, Zhongdao
  Wang, James Kwok, Ping Luo, Huchuan Lu, and Zhenguo Li.
\newblock {PixArt}-$\alpha$: Fast training of diffusion transformer for
  photorealistic text-to-image synthesis.
\newblock In \emph{International Conference on Learning Representations}, 2024.

\bibitem[Cipriano et~al.(2026)Cipriano, Zini, Schild, Teutschbein, Mimi,
  Cornia, Baraldi, and de~Melo]{svgscore2026}
Marco Cipriano, Leonardo Zini, Alexandra Schild, Valentin Teutschbein, Afsana
  Mimi, Marcella Cornia, Lorenzo Baraldi, and Gerard de~Melo.
\newblock {SVG-Score}: Human-aligned evaluation of text-to-{SVG} generation.
\newblock \emph{arXiv preprint arXiv:2609.03806}, 2026.

\bibitem[Esser et~al.(2024)Esser, Kulal, Blattmann, Entezari, M{\"u}ller,
  Saini, Levi, Lorenz, Sauer, Boesel, Podell, Dockhorn, English, Lacey,
  Goodwin, Marek, and Rombach]{esser2024sd3}
Patrick Esser, Sumith Kulal, Andreas Blattmann, Rahim Entezari, Jonas
  M{\"u}ller, Harry Saini, Yam Levi, Dominik Lorenz, Axel Sauer, Frederic
  Boesel, Dustin Podell, Tim Dockhorn, Zion English, Kyle Lacey, Alex Goodwin,
  Yannik Marek, and Robin Rombach.
\newblock Scaling rectified flow transformers for high-resolution image
  synthesis.
\newblock In \emph{International Conference on Machine Learning}, 2024.

\bibitem[Frans et~al.(2022)Frans, Soros, and Witkowski]{frans2022clipdraw}
Kevin Frans, Lisa~B. Soros, and Olaf Witkowski.
\newblock {CLIPDraw}: Exploring text-to-drawing synthesis through
  language-image encoders.
\newblock In \emph{Advances in Neural Information Processing Systems}, 2022.

\bibitem[Gadre et~al.(2023)]{gadre2023datacomp}
Samir~Yitzhak Gadre et~al.
\newblock {DataComp}: In search of the next generation of multimodal datasets.
\newblock In \emph{Advances in Neural Information Processing Systems Datasets
  and Benchmarks Track}, 2023.

\bibitem[{Google Creative Lab}(2017)]{quickdraw}
{Google Creative Lab}.
\newblock The {Quick, Draw!} dataset.
\newblock \url{https://github.com/googlecreativelab/quickdraw-dataset}, 2017.

\bibitem[Greydanus(2026)]{greydanus2026pengpt}
Sam Greydanus.
\newblock {PenGPT}: A generative transformer for handwriting and sketches.
\newblock \emph{arXiv preprint arXiv:2611.38036}, 2026.

\bibitem[Ha and Eck(2018)]{ha2018sketchrnn}
David Ha and Douglas Eck.
\newblock A neural representation of sketch drawings.
\newblock In \emph{International Conference on Learning Representations}, 2018.

\bibitem[Hessel et~al.(2021)Hessel, Holtzman, Forbes, Le~Bras, and
  Choi]{hessel2021clipscore}
Jack Hessel, Ari Holtzman, Maxwell Forbes, Ronan Le~Bras, and Yejin Choi.
\newblock {CLIPScore}: A reference-free evaluation metric for image captioning.
\newblock In \emph{Proceedings of the Conference on Empirical Methods in
  Natural Language Processing}, 2021.

\bibitem[Ho and Salimans(2022)]{ho2022cfg}
Jonathan Ho and Tim Salimans.
\newblock Classifier-free diffusion guidance.
\newblock \emph{arXiv preprint arXiv:2207.12598}, 2022.

\bibitem[Ilharco et~al.(2023)Ilharco, Ribeiro, Wortsman, Gururangan, Schmidt,
  Hajishirzi, and Farhadi]{ilharco2023taskarith}
Gabriel Ilharco, Marco~Tulio Ribeiro, Mitchell Wortsman, Suchin Gururangan,
  Ludwig Schmidt, Hannaneh Hajishirzi, and Ali Farhadi.
\newblock Editing models with task arithmetic.
\newblock In \emph{International Conference on Learning Representations}, 2023.

\bibitem[Jain et~al.(2023)Jain, Xie, and Abbeel]{jain2023vectorfusion}
Ajay Jain, Amber Xie, and Pieter Abbeel.
\newblock {VectorFusion}: Text-to-{SVG} by abstracting pixel-based diffusion
  models.
\newblock In \emph{Proceedings of the IEEE/CVF Conference on Computer Vision
  and Pattern Recognition}, 2023.

\bibitem[Karras et~al.(2024)Karras, Aittala, Kynk{\"a}{\"a}nniemi, Lehtinen,
  Aila, and Laine]{karras2024autoguidance}
Tero Karras, Miika Aittala, Tuomas Kynk{\"a}{\"a}nniemi, Jaakko Lehtinen, Timo
  Aila, and Samuli Laine.
\newblock Guiding a diffusion model with a bad version of itself.
\newblock In \emph{Advances in Neural Information Processing Systems}, 2024.

\bibitem[Kuhn(1955)]{kuhn1955hungarian}
Harold~W. Kuhn.
\newblock The {H}ungarian method for the assignment problem.
\newblock \emph{Naval Research Logistics Quarterly}, 2\penalty0
  (1--2):\penalty0 83--97, 1955.

\bibitem[Kynk{\"a}{\"a}nniemi et~al.(2024)Kynk{\"a}{\"a}nniemi, Aittala,
  Karras, Laine, Aila, and Lehtinen]{kynkaanniemi2024interval}
Tuomas Kynk{\"a}{\"a}nniemi, Miika Aittala, Tero Karras, Samuli Laine, Timo
  Aila, and Jaakko Lehtinen.
\newblock Applying guidance in a limited interval improves sample and
  distribution quality in diffusion models.
\newblock In \emph{Advances in Neural Information Processing Systems}, 2024.

\bibitem[Lee et~al.(2019)Lee, Lee, Kim, Kosiorek, Choi, and
  Teh]{lee2019settransformer}
Juho Lee, Yoonho Lee, Jungtaek Kim, Adam Kosiorek, Seungjin Choi, and Yee~Whye
  Teh.
\newblock Set transformer: A framework for attention-based
  permutation-invariant neural networks.
\newblock In \emph{International Conference on Machine Learning}, 2019.

\bibitem[Li et~al.(2020)Li, Luk{\'a}{\v{c}}, Gharbi, and
  Ragan-Kelley]{li2020diffvg}
Tzu-Mao Li, Michal Luk{\'a}{\v{c}}, Micha{\"e}l Gharbi, and Jonathan
  Ragan-Kelley.
\newblock Differentiable vector graphics rasterization for editing and
  learning.
\newblock \emph{ACM Transactions on Graphics (Proc. SIGGRAPH Asia)},
  39\penalty0 (6), 2020.

\bibitem[Liang et~al.(2026)Liang, Zhou, Liu, Liao, Qiao, Zhang, Yu, Yin, and
  Sun]{svgfaith2026}
Guotao Liang, Haitao Zhou, Biao Liu, Huanxuan Liao, Lingfeng Qiao, Qian-Wen
  Zhang, Qian Yu, Di~Yin, and Xing Sun.
\newblock {SVGFaith}: A two-layer meta-evaluation of faithfulness metrics for
  text-to-{SVG} generation.
\newblock \emph{arXiv preprint arXiv:2611.06048}, 2026.

\bibitem[Lin et~al.(2014)Lin, Maire, Belongie, Bourdev, Girshick, Hays, Perona,
  Ramanan, Zitnick, and Doll{\'a}r]{lin2014coco}
Tsung-Yi Lin, Michael Maire, Serge Belongie, Lubomir Bourdev, Ross Girshick,
  James Hays, Pietro Perona, Deva Ramanan, C.~Lawrence Zitnick, and Piotr
  Doll{\'a}r.
\newblock Microsoft {COCO}: Common objects in context.
\newblock In \emph{European Conference on Computer Vision (ECCV)}, 2014.
\newblock arXiv:1405.0312.

\bibitem[Lipman et~al.(2023)Lipman, Chen, Ben-Hamu, Nickel, and
  Le]{lipman2023flow}
Yaron Lipman, Ricky T.~Q. Chen, Heli Ben-Hamu, Maximilian Nickel, and Matt Le.
\newblock Flow matching for generative modeling.
\newblock In \emph{International Conference on Learning Representations}, 2023.

\bibitem[Liu et~al.(2023)Liu, Gong, and Liu]{liu2023rectified}
Xingchao Liu, Chengyue Gong, and Qiang Liu.
\newblock Flow straight and fast: Learning to generate and transfer data with
  rectified flow.
\newblock In \emph{International Conference on Learning Representations}, 2023.

\bibitem[Luo et~al.(2023)Luo, Tan, Huang, Li, and Zhao]{luo2023lcm}
Simian Luo, Yiqin Tan, Longbo Huang, Jian Li, and Hang Zhao.
\newblock Latent consistency models: Synthesizing high-resolution images with
  few-step inference.
\newblock \emph{arXiv preprint arXiv:2310.04378}, 2023.

\bibitem[Ma et~al.(2022)Ma, Zhou, Xu, Sun, Filev, Orlov, Fu, and
  Shi]{ma2022live}
Xu~Ma, Yuqian Zhou, Xingqian Xu, Bin Sun, Valerii Filev, Nikita Orlov, Yun Fu,
  and Humphrey Shi.
\newblock Towards layer-wise image vectorization.
\newblock In \emph{Proceedings of the IEEE/CVF Conference on Computer Vision
  and Pattern Recognition}, 2022.

\bibitem[{Openclipart contributors}(2026)]{openclipart}
{Openclipart contributors}.
\newblock Openclipart.
\newblock \url{https://openclipart.org}; mirror
  \url{https://huggingface.co/datasets/nyuuzyou/openclipart}, 2026.
\newblock Public-domain (CC0) clip art, accessed 2026.

\bibitem[Peebles and Xie(2023)]{peebles2023dit}
William Peebles and Saining Xie.
\newblock Scalable diffusion models with transformers.
\newblock In \emph{Proceedings of the IEEE/CVF International Conference on
  Computer Vision}, 2023.

\bibitem[Pooladian et~al.(2023)Pooladian, Ben-Hamu, Domingo-Enrich, Amos,
  Lipman, and Chen]{pooladian2023multisample}
Aram-Alexandre Pooladian, Heli Ben-Hamu, Carles Domingo-Enrich, Brandon Amos,
  Yaron Lipman, and Ricky T.~Q. Chen.
\newblock Multisample flow matching: Straightening flows with minibatch
  couplings.
\newblock In \emph{International Conference on Machine Learning}, 2023.

\bibitem[{Qwen Team}(2024)]{qwen25}
{Qwen Team}.
\newblock {Qwen2.5} technical report.
\newblock \emph{arXiv preprint arXiv:2412.15115}, 2024.

\bibitem[{Qwen Team}(2025)]{qwen3vl2025}
{Qwen Team}.
\newblock {Qwen3-VL} technical report.
\newblock \emph{arXiv preprint arXiv:2511.21631}, 2025.

\bibitem[Radford et~al.(2021)Radford, Kim, Hallacy, Ramesh, Goh, Agarwal,
  Sastry, Askell, Mishkin, Clark, Krueger, and Sutskever]{radford2021clip}
Alec Radford, Jong~Wook Kim, Chris Hallacy, Aditya Ramesh, Gabriel Goh,
  Sandhini Agarwal, Girish Sastry, Amanda Askell, Pamela Mishkin, Jack Clark,
  Gretchen Krueger, and Ilya Sutskever.
\newblock Learning transferable visual models from natural language
  supervision.
\newblock In \emph{International Conference on Machine Learning}, 2021.

\bibitem[Rodriguez et~al.(2025{\natexlab{a}})Rodriguez, Puri, Agarwal, Laradji,
  Rodriguez, Rajeswar, Vazquez, Pal, and Pedersoli]{rodriguez2025starvector}
Juan~A. Rodriguez, Abhay Puri, Shubham Agarwal, Issam~H. Laradji, Pau
  Rodriguez, Sai Rajeswar, David Vazquez, Christopher Pal, and Marco Pedersoli.
\newblock {StarVector}: Generating scalable vector graphics code from images
  and text.
\newblock In \emph{Proceedings of the IEEE/CVF Conference on Computer Vision
  and Pattern Recognition}, 2025{\natexlab{a}}.

\bibitem[Rodriguez et~al.(2025{\natexlab{b}})Rodriguez, Zhang, Puri, Feizi,
  Pramanik, Wichmann, Mondal, Samsami, Awal, Taslakian, Gella, Rajeswar,
  Vazquez, Pal, and Pedersoli]{rodriguez2025rlrf}
Juan~A. Rodriguez, Haotian Zhang, Abhay Puri, Aarash Feizi, Rishav Pramanik,
  Pascal Wichmann, Arnab Mondal, Mohammad~Reza Samsami, Rabiul Awal, Perouz
  Taslakian, Spandana Gella, Sai Rajeswar, David Vazquez, Christopher Pal, and
  Marco Pedersoli.
\newblock Rendering-aware reinforcement learning for vector graphics
  generation.
\newblock \emph{arXiv preprint arXiv:2505.20793}, 2025{\natexlab{b}}.

\bibitem[{The resvg authors}(2026)]{resvg}
{The resvg authors}.
\newblock resvg: An {SVG} rendering library.
\newblock \url{https://github.com/linebender/resvg}, 2026.
\newblock Software, accessed 2026.

\bibitem[Tong et~al.(2024)Tong, Fatras, Malkin, Huguet, Zhang, Rector-Brooks,
  Wolf, and Bengio]{tong2024otcfm}
Alexander Tong, Kilian Fatras, Nikolay Malkin, Guillaume Huguet, Yanlei Zhang,
  Jarrid Rector-Brooks, Guy Wolf, and Yoshua Bengio.
\newblock Improving and generalizing flow-based generative models with
  minibatch optimal transport.
\newblock \emph{Transactions on Machine Learning Research}, 2024.

\bibitem[{Vision Cortex}(2026)]{vtracer}
{Vision Cortex}.
\newblock {VTracer}: Raster to vector graphics converter.
\newblock \url{https://github.com/visioncortex/vtracer}, 2026.
\newblock Software, accessed 2026.

\bibitem[Wang et~al.(2025)Wang, Yin, Wei, Zeng, Gu, Ye, Gao, Wang, Zhang, Li,
  Guo, Wang, Chen, Qiao, and Zhang]{wang2025internsvg}
Haomin Wang, Jinhui Yin, Qi~Wei, Wenguang Zeng, Lixin Gu, Shenglong Ye,
  Zhangwei Gao, Yaohui Wang, Yanting Zhang, Yuanqi Li, Yanwen Guo, Wenhai Wang,
  Kai Chen, Yu~Qiao, and Hongjie Zhang.
\newblock {InternSVG}: Towards unified {SVG} tasks with multimodal large
  language models.
\newblock \emph{arXiv preprint arXiv:2510.11341}, 2025.

\bibitem[Wortsman et~al.(2022{\natexlab{a}})Wortsman, Ilharco, Gadre, Roelofs,
  Gontijo-Lopes, Morcos, Namkoong, Farhadi, Carmon, Kornblith, and
  Schmidt]{wortsman2022soups}
Mitchell Wortsman, Gabriel Ilharco, Samir~Yitzhak Gadre, Rebecca Roelofs,
  Raphael Gontijo-Lopes, Ari~S. Morcos, Hongseok Namkoong, Ali Farhadi, Yair
  Carmon, Simon Kornblith, and Ludwig Schmidt.
\newblock Model soups: Averaging weights of multiple fine-tuned models improves
  accuracy without increasing inference time.
\newblock In \emph{International Conference on Machine Learning},
  2022{\natexlab{a}}.

\bibitem[Wortsman et~al.(2022{\natexlab{b}})Wortsman, Ilharco, Kim, Li,
  Kornblith, Roelofs, Gontijo-Lopes, Hajishirzi, Farhadi, Namkoong, and
  Schmidt]{wortsman2022wise}
Mitchell Wortsman, Gabriel Ilharco, Jong~Wook Kim, Mike Li, Simon Kornblith,
  Rebecca Roelofs, Raphael Gontijo-Lopes, Hannaneh Hajishirzi, Ali Farhadi,
  Hongseok Namkoong, and Ludwig Schmidt.
\newblock Robust fine-tuning of zero-shot models.
\newblock In \emph{IEEE/CVF Conference on Computer Vision and Pattern
  Recognition}, 2022{\natexlab{b}}.

\bibitem[Wu et~al.(2023)Wu, Su, Ma, and Liao]{wu2023iconshop}
Ronghuan Wu, Wanchao Su, Kede Ma, and Jing Liao.
\newblock {IconShop}: Text-guided vector icon synthesis with autoregressive
  transformers.
\newblock \emph{ACM Transactions on Graphics (Proc. SIGGRAPH Asia)},
  42\penalty0 (6), 2023.

\bibitem[Xing et~al.(2024{\natexlab{a}})Xing, Hu, Xue, Zhang, Li, Wang, Xu, and
  Yu]{xing2024svgfusion}
Ximing Xing, Juncheng Hu, Ziteng Xue, Jing Zhang, Buyu Li, Sheng Wang, Dong Xu,
  and Qian Yu.
\newblock {SVGFusion}: A {VAE}-diffusion transformer for vector graphic
  generation.
\newblock \emph{arXiv preprint arXiv:2412.10437}, 2024{\natexlab{a}}.

\bibitem[Xing et~al.(2024{\natexlab{b}})Xing, Zhou, Wang, Zhang, Xu, and
  Yu]{xing2024svgdreamer}
Ximing Xing, Haitao Zhou, Chuang Wang, Jing Zhang, Dong Xu, and Qian Yu.
\newblock {SVGDreamer}: Text guided {SVG} generation with diffusion model.
\newblock In \emph{Proceedings of the IEEE/CVF Conference on Computer Vision
  and Pattern Recognition}, 2024{\natexlab{b}}.

\bibitem[Yang et~al.(2025)Yang, Cheng, Chen, Zeng, Yin, Zhang, Wang, Yu, Ma,
  and Jiang]{yang2025omnisvg}
Yiying Yang, Wei Cheng, Sijin Chen, Xianfang Zeng, Fukun Yin, Jiaxu Zhang, Liao
  Wang, Gang Yu, Xingjun Ma, and Yu-Gang Jiang.
\newblock {OmniSVG}: A unified scalable vector graphics generation model.
\newblock \emph{arXiv preprint arXiv:2504.06263}, 2025.

\bibitem[Yu et~al.(2022)Yu, Xu, Koh, Luong, Baid, Wang, Vasudevan, Ku, Yang,
  Ayan, Hutchinson, Han, Parekh, Li, Zhang, Baldridge, and Wu]{yu2022parti}
Jiahui Yu, Yuanzhong Xu, Jing~Yu Koh, Thang Luong, Gunjan Baid, Zirui Wang,
  Vijay Vasudevan, Alexander Ku, Yinfei Yang, Burcu~Karagol Ayan, Ben
  Hutchinson, Wei Han, Zarana Parekh, Xin Li, Han Zhang, Jason Baldridge, and
  Yonghui Wu.
\newblock Scaling autoregressive models for content-rich text-to-image
  generation.
\newblock \emph{arXiv preprint arXiv:2206.10789}, 2022.

\bibitem[{Z-Image Team}(2025)]{zimage2025}
{Z-Image Team}.
\newblock {Z-Image}: An efficient image generation foundation model with
  single-stream diffusion transformer.
\newblock \emph{arXiv preprint arXiv:2511.22699}, 2025.

\bibitem[Zaheer et~al.(2017)Zaheer, Kottur, Ravanbakhsh, Poczos, Salakhutdinov,
  and Smola]{zaheer2017deepsets}
Manzil Zaheer, Satwik Kottur, Siamak Ravanbakhsh, Barnabas Poczos, Ruslan
  Salakhutdinov, and Alexander Smola.
\newblock Deep sets.
\newblock In \emph{Advances in Neural Information Processing Systems}, 2017.

\bibitem[Zhang et~al.(2024)Zhang, Zhao, and Liao]{zhang2024neuralpath}
Peiying Zhang, Nanxuan Zhao, and Jing Liao.
\newblock Text-to-vector generation with neural path representation.
\newblock \emph{ACM Transactions on Graphics (Proc. SIGGRAPH)}, 43\penalty0
  (4), 2024.

\bibitem[Zhang et~al.(2025)Zhang, Zhao, and Liao]{zhang2025style}
Peiying Zhang, Nanxuan Zhao, and Jing Liao.
\newblock Style customization of text-to-vector generation with image diffusion
  priors.
\newblock In \emph{ACM SIGGRAPH 2025 Conference Papers}, 2025.

\bibitem[Zheng et~al.(2023)Zheng, Chiang, Sheng, Zhuang, Wu, Zhuang, Lin, Li,
  Li, Xing, Zhang, Gonzalez, and Stoica]{zheng2023judge}
Lianmin Zheng, Wei-Lin Chiang, Ying Sheng, Siyuan Zhuang, Zhanghao Wu, Yonghao
  Zhuang, Zi~Lin, Zhuohan Li, Dacheng Li, Eric~P. Xing, Hao Zhang, Joseph~E.
  Gonzalez, and Ion Stoica.
\newblock Judging {LLM}-as-a-judge with {MT-Bench} and chatbot arena.
\newblock In \emph{Advances in Neural Information Processing Systems Datasets
  and Benchmarks Track}, 2023.

\bibitem[Zhou et~al.(2023)Zhou, Liu, Xu, Iyer, Sun, Mao, Ma, Efrat, Yu, Yu,
  Zhang, Ghosh, Lewis, Zettlemoyer, and Levy]{zhou2023lima}
Chunting Zhou, Pengfei Liu, Puxin Xu, Srini Iyer, Jiao Sun, Yuning Mao, Xuezhe
  Ma, Avia Efrat, Ping Yu, Lili Yu, Susan Zhang, Gargi Ghosh, Mike Lewis, Luke
  Zettlemoyer, and Omer Levy.
\newblock {LIMA}: Less is more for alignment.
\newblock In \emph{Advances in Neural Information Processing Systems}, 2023.

\bibitem[Zhou et~al.(2026)Zhou, Yang, Xu, and Huang]{zhou2026sketchflow}
Jin Zhou, Hongliang Yang, Pengfei Xu, and Hui Huang.
\newblock {SketchFlow}: Zero-shot vector sketch generation via {GMM} prior flow
  in {CLIP} latent space.
\newblock In \emph{ACM SIGGRAPH Asia 2026 Conference Papers}, 2026.
\newblock \doi{10.1145/3829340.3842307}.

\end{thebibliography}

\clearpage
\appendix
\renewcommand{\thesection}{S\arabic{section}}
\renewcommand{\thetable}{S\arabic{table}}
\renewcommand{\thefigure}{S\arabic{figure}}
\renewcommand{\theHtable}{S\arabic{table}}
\renewcommand{\theHfigure}{S\arabic{figure}}
\setcounter{table}{0}
\setcounter{figure}{0}

\begin{center}
  {\Large\bfseries Supplementary Material}
\end{center}

\section{All blind tests of development}

Table~\ref{tab:history} lists every test whose records were kept. A model became the default only after its test, by the developer's decision. VLM results
were not looked at before the labels were complete, except in test 43, whose pairs reuse drawings of an automatic comparison that had already been analysed.
The first two tests are kept only as summary counts.

\begin{table}[H]
  \centering\scriptsize\setlength{\tabcolsep}{4pt}\renewcommand{\arraystretch}{0.96}
  \caption{All 43 blind pairwise tests of development in chronological order; 22 led to an adopted change. M: 55M, L: 420M parameters. W\vs L: decided pairs won
  by the changed model and by the control; $p$: two-sided sign test on the decided pairs. In test 42 framed and unframed drawings were never told apart. Test 43 includes 40 long prompts
  (14\vs3).}
  \label{tab:history}
  \begin{tabular}{@{}rl>{\raggedright\arraybackslash}p{6.1cm}rrrl@{}}
    \toprule
    & Changed model vs.\ control & Change & W\vs L & Same / neither & $p$ & Adopted \\
    \midrule
1 & v10c-M vs.\ v10-M & VLM-rejected training rows removed & 14\vs10 & -- & .541 & yes \\
2 & v11-M vs.\ v10c-M & Z-Image teacher replaces LCM (data share) & 19\vs8 & -- & .052 & yes \\
3 & v15-M vs.\ v14-M & under-painted data (fragments halved) & 15\vs19 & 14 / 32 & .608 & no \\
4 & v15r-M vs.\ v14-M & contact loss + self-conditioning & 14\vs27 & 4 / 35 & .060 & no \\
5 & v16-M vs.\ v14-M & cleaner vectorization (merged colours, faces) & 14\vs27 & 8 / 31 & .060 & no \\
6 & v13b-L vs.\ v13b-M & L vs M on the uncurated data & 24\vs24 & 4 / 28 & 1 & no \\
7 & style id vs.\ no style id & inference style id `zimage' vs none & 20\vs13 & 22 / 25 & .296 & no \\
8 & v17-M vs.\ v14-M & VTracer data + 256-point codec & 4\vs44 & 1 / 31 & $<$.001 & no \\
9 & v18-M vs.\ v14-M & + outline-ring fix & 5\vs42 & 3 / 30 & $<$.001 & no \\
10 & v19a-M vs.\ v14-M & + tokens copied $\times$3 & 6\vs36 & 4 / 34 & $<$.001 & no \\
11 & v19b-M vs.\ v14-M & + paths split (124 paths) & 5\vs34 & 10 / 31 & $<$.001 & no \\
12 & v20y-M vs.\ v14-M & 2$\times$2: old data + 256-point codec & 4\vs40 & 4 / 32 & $<$.001 & no \\
13 & v20x-M vs.\ v14-M & 2$\times$2: VTracer data + 64-point codec & 25\vs22 & 16 / 17 & .771 & no \\
14 & v21-M vs.\ v14-M & VTracer data + interior lines & 15\vs23 & 20 / 22 & .256 & no \\
15 & v20x-L vs.\ v20x-M & L vs M on the cleaner data & 24\vs13 & 23 / 20 & .099 & yes \\
16 & v20x-L vs.\ v14-M & L (clean data) vs previous control & 26\vs15 & 21 / 18 & .117 & yes \\
17 & v20x-L, 30 steps vs.\ v20x-L & 30 instead of 60 steps & 7\vs16 & 24 / 33 & .093 & no \\
18 & v20x-L, 30 steps vs.\ v20x-L & 30 steps $\times$ 2 candidates & 6\vs22 & 20 / 32 & .004 & no \\
19 & v22-L vs.\ v20x-L & subtraction: 4 bad sources removed & 30\vs14 & 18 / 18 & .023 & yes \\
20 & v23-L vs.\ v22-L & scene settings + mild viewpoints & 26\vs29 & 43 / 22 & .788 & no \\
21 & v24-L vs.\ v22-L & strong viewpoint data & 13\vs30 & 36 / 41 & .014 & no \\
22 & v25-L vs.\ v22-L & `isometric view' tag on place captions & 34\vs20 & 47 / 19 & .076 & yes \\
23 & v25-L looped vs.\ v25-L & looped transformer core (3 visits) & 16\vs28 & 60 / 16 & .096 & no \\
24 & v26-L vs.\ v25-L & everyday-concept pilot (median 2 pics) & 22\vs25 & 75 / 38 & .771 & no \\
25 & v27-L vs.\ v25-L & everyday concepts + subject top-up & 45\vs33 & 82 / 40 & .213 & yes \\
26 & v28-L vs.\ v27-L & canonical-pose animal redraws & 26\vs18 & 59 / 21 & .291 & yes \\
27 & v29-L vs.\ v28-L & path split (pilot animals) & 21\vs22 & 58 / 23 & 1 & no \\
28 & v30-L vs.\ v28-L & path split, full rebuild & 27\vs23 & 57 / 17 & .672 & yes \\
29 & v30-L +10k vs.\ v30-L & +10k steps on the same data & 15\vs18 & 72 / 19 & .728 & no \\
30 & v32-L vs.\ v30-L & concept top-up + Openclipart removed & 30\vs18 & 96 / 24 & .111 & yes \\
31 & v32c-L (58k) vs.\ v32-L & clean retrain (58k steps) vs continued model & 35\vs30 & 89 / 14 & .620 & yes \\
32 & v32c-L vs.\ v32c-L (58k) & clean retrain: 100k vs 58k (LR anneal) & 28\vs7 & 113 / 20 & $<$.001 & yes \\
33 & v32c-L vs.\ v32-L & clean retrain (100k steps) vs continued model & 30\vs12 & 108 / 18 & .008 & yes \\
34 & v33c-L vs.\ v32c-L & people / places / culture top-up & 29\vs23 & 74 / 23 & .488 & yes \\
35 & v34c-L vs.\ v33c-L & school-subject top-up & 22\vs9 & 84 / 47 & .029 & yes \\
36 & v34c-L guided vs.\ v34c-L & autoguidance by an earlier checkpoint & 14\vs9 & 93 / 46 & .405 & no \\
37 & v34cf-L vs.\ v34c-L & +30k steps, token layers re-initialized & 21\vs12 & 90 / 39 & .163 & yes \\
38 & v34cf-late-L vs.\ v34cf-L +10k & more weight on low noise vs plain +10k steps & 12\vs10 & 111 / 29 & .832 & yes \\
39 & v36-L vs.\ v34cf-late-L & trades and school-subject top-up & 30\vs14 & 97 / 19 & .023 & yes \\
40 & v37-L vs.\ v36-L & weak concepts redrawn, removals, recaptions & 25\vs7 & 99 / 29 & .002 & yes \\
41 & v37-LE vs.\ v37-L & + more weight near pure noise (same data) & 15\vs10 & 107 / 28 & .424 & yes \\
42 & v37-LE framed vs.\ v37-LE & framing after selection (scenes, close-ups) & 0\vs0 & 30 / 18 & -- & yes \\
43 & v40 vs.\ v37-LE & descriptive captions, more weight for rare concepts & 29\vs16 & 117 / 18 & .072 & yes \\
    \bottomrule
  \end{tabular}
\end{table}

\section{Additional development results}

\paragraph{Automatic metrics.} Table~\ref{tab:metrics} lists the cases where an automatic score and the blind test disagreed. Fragment
counts measure cleanliness, not content: the contact-loss model was the cleanest we trained, but drew a bicycle as two wheels.

\begin{table}[H]
  \centering\footnotesize
  \caption{Cases where an automatic metric disagreed with the blind test (last row: with a stricter VLM measure).}
  \label{tab:metrics}
  \begin{tabular}{@{}>{\raggedright\arraybackslash}p{4.4cm}>{\raggedright\arraybackslash}p{6.0cm}>{\raggedright\arraybackslash}p{4.4cm}@{}}
    \toprule
    Case & Metric said & Blind test (changed\vs control) \\
    \midrule
    Picking candidates by VLM clarity instead of CLIP & clear 30.7\% vs.\ about 20\% & 14\vs13 \\
    Scenes of an early model (v13b) & VLM named 36.9\% vs.\ 53.0\% (worse, $p<.001$) & 13\vs3 (better) \\
    Larger model on uncurated data & VLM objects 81.9\% vs.\ 78.4\% & 24\vs24 \\
    Under-painted data (v15) & broken drawings 52\% $\to$ 33\% & 15\vs19 \\
    Contact loss (v15r) & broken 13\%, scene clarity higher & objects 4\vs17 \\
    30 vs.\ 60 sampling steps & pieces, fragments and CLIP unchanged & 7\vs16; 6\vs22 with 2 candidates \\
    Scene-setting data (v23) & hard set clear 34\% $\to$ 39\% & 26\vs29 \\
    Strong viewpoint data (v24) & VLM viewpoint accuracy 35\% $\to$ 50\% & 13\vs30 \\
    More weight on low noise (v34cf) & late loss $\times$0.955; new topics clear 17.1\% $\to$ 26.8\% & 12\vs10 (111 same) \\
    External benchmark, early version & SketchFlow highest CLIP on MMSVG-Bench & (clear: 5.3\% vs.\ 14.7\% for OmniSVG-8B) \\
    \bottomrule
  \end{tabular}
\end{table}

\paragraph{Fragmentation.} When real drawings are noised and restored, broken pieces already appear if restoration starts at $t=0.8$, equally on training and held-out
drawings, so the cause is under-fitting of relative placement. In a one-step restoration of 80 held-out drawings at $t=0.9$, the true centre of each path
removes 27.9\% of the image error (95\% interval 24.6 to 31.4), but a common shift of the whole drawing only 1.5\%; centres, scale and shape together remove 93\%.

\paragraph{Techniques without a gain.} Table~\ref{tab:negatives} summarizes the techniques that were tried late in development and did not improve the
model. Most were judged by the VLM and by geometric measures only.

\begin{table}[H]
  \centering\footnotesize
  \caption{Techniques tried without a gain. Clear rates are from the VLM judge.}
  \label{tab:negatives}
  \begin{tabular}{@{}>{\raggedright\arraybackslash}p{6.2cm}>{\raggedright\arraybackslash}p{9.0cm}@{}}
    \toprule
    Technique & Result \\
    \midrule
    Other text encoders (trained refiner on CLIP; 1.5B language model) & same held-out loss as CLIP \\
    Autoguidance by an earlier checkpoint~\citep{karras2024autoguidance} & new topics clear 11.8\% $\to$ 15.9\% ($p=.087$); blind 14\vs9, 93 same \\
    Path codec with an oriented box (length, width, angle) & hard set clear 58.3\% $\to$ 35.7\%; thin tools not better \\
    Weight extrapolation, averaging and interpolation~\citep{ilharco2023taskarith,wortsman2022soups,wortsman2022wise} & worse than the trained model, or a 0.2\% lower late loss at best \\
    Guidance only for $0.1\leq t<0.8$~\citep{kynkaanniemi2024interval} & 4 more clear drawings of 32, then 1 fewer on a second prompt set \\
    More paths per drawing & 25\% more paths, 1 more clear drawing of 32 \\
    Loss on visible boundaries and joins & offset error 1\% lower than an equal continuation, but the drawings drifted \\
    Networks that correct path centres from frozen features & centre error 0.23\% lower at best; with ideal step sizes 1.05\% \\
    Rotating training drawings by $\pm3^\circ$ & +2.5 points clear [$-$0.6, +5.6]; parts of scenes $-$5.9 points \\
    More sampling weight for rare concepts & +1.1 points clear [$-$2.2, +4.8] (Table~\ref{tab:release}); kept in v40 \\
    \bottomrule
  \end{tabular}
\end{table}

\paragraph{The last fine-tuning round.} Table~\ref{tab:release} compares three arms of 20k steps from v37-LE on the same cleaned pictures: without the long captions, with
them, and with them plus more sampling weight for rare concepts. The last arm is v40. Our written rule pointed to the first arm because the long captions had not improved
whole-sentence correctness; we chose the third because it equals the first on short prompts and is much clearer on long ones. The
same VLM wrote the captions and test sentences and judged the drawings, so the gain on sentences written by people may be smaller.

\begin{table}[H]
  \centering\footnotesize
  \caption{The last fine-tuning round: rates over all candidates in \% from the VLM judge, with the same prompts and noise for all
  models. Short: 448 prompts, 3,248 drawings per model; long: 120 unseen sentences $\times$ 4. Last column: v40 minus v37-LE in points with a
  95\% bootstrap interval over prompts.}
  \label{tab:release}
  \begin{tabular}{@{}lrrrrl@{}}
    \toprule
     & v37-LE & No long & Long & v40 (long capt., & v40 $-$ v37-LE \\
     & (parent) & captions & captions & rare weighted) & \\
    \midrule
    Short prompts, clear & 38.6 & 40.3 & 39.1 & 40.2 & +1.6 [+0.1, +3.1] \\
    \quad 80 older prompts & 59.4 & 61.6 & 60.3 & 61.9 & +2.5 [$-$1.6, +6.6] \\
    \quad 67 new and re-weighted concepts & 25.9 & 25.2 & 25.5 & 26.6 & +0.7 [$-$2.6, +4.1] \\
    Long prompts, clear & 17.3 & 17.7 & 29.0 & 29.0 & +11.7 [+7.3, +16.3] \\
    Long prompts, whole sentence correct & 45.2 & 42.0 & 44.5 & 46.1 & +0.9 [$-$3.8, +5.5] \\
    \bottomrule
  \end{tabular}
\end{table}

\section{Additional benchmark results}

Table~\ref{tab:benchfull} gives all measures for every system and for earlier versions of our model. Our OmniSVG runs reproduce the CLIP scores that its authors report on
MMSVG-Bench (8B: 0.269 vs.\ 0.276 on icons, 0.213 vs.\ 0.231 on illustrations). About a third of its MMSVG-Bench drawings (106 of 298 valid ones) run into its default limit of
1,536 tokens; raising the limit to 4,096 did not help on 24 such prompts, so we keep the default. Against its parent v37-LE, v40 is level on studio58 (9\vs10) and not significantly
better on MMSVG-Bench (42\vs28, $p=.12$). Framing does not change the clear rate on either suite.

\begin{table}[H]
  \centering\scriptsize
  \caption{All benchmark measures (VLM judge Qwen3-VL-8B; named and clear in \% with Wilson 95\% intervals). CLIP: cosine between image and
  prompt; broken: share of drawings with at least three stray pieces; elem.: median number of SVG primitives; KB: median gzip size. The names
  v11-M to v37-LE are earlier versions of our model.}
  \label{tab:benchfull}
  \begin{tabular}{@{}lrrrrrrr@{}}
    \toprule
    System & Params & Named & Clear & CLIP & Broken & Elem. & KB \\
    \midrule
\multicolumn{8}{@{}l}{\emph{Studio58}} \\
\textbf{DreamDraw v40 (ours)} & 420M & 89.1 [84, 93] & 85.6 [80, 90] & 0.307 & 5.7 & 96 & 107.0 \\
v37-LE (parent of v40) & 420M & 92.5 [88, 96] & 86.2 [80, 91] & 0.308 & 5.7 & 96 & 107.5 \\
v37-LE without framing & 420M & 92.5 [88, 96] & 86.2 [80, 91] & 0.309 & 5.2 & 96 & 106.9 \\
v33c-L & 420M & 92.5 [88, 96] & 82.2 [76, 87] & 0.307 & 1.7 & 90 & 100.2 \\
v32c-L (clean base) & 420M & 87.9 [82, 92] & 81.0 [75, 86] & 0.307 & 4.0 & 72 & 83.7 \\
v33c-L, 1 candidate & 420M & 87.4 [82, 92] & 77.6 [71, 83] & 0.298 & 4.0 & 62 & 72.1 \\
v11-M & 55M & 77.6 [71, 83] & 30.5 [24, 38] & 0.303 & 2.3 & 48 & 52.7 \\
SketchFlow & 140M & 46.6 [39, 54] & 10.9 [7, 16] & 0.286 & 20.7 & 65 & 7.4 \\
OmniSVG1.1-8B & 8.6B & 19.5 [14, 26] & 17.8 [13, 24] & 0.240 & 2.9 & 8 & 0.7 \\
OmniSVG1.1-4B & 3.8B & 17.2 [12, 24] & 14.9 [10, 21] & 0.230 & 2.3 & 2 & 0.5 \\
Qwen2.5-7B writes SVG & 7.6B & 13.2 [9, 19] & 5.7 [3, 10] & 0.241 & 0.6 & 8 & 0.3 \\
\textit{Z-Image + our vectorizer} & 6B & 95.4 [91, 98] & 91.4 [86, 95] & 0.311 & 2.9 & 140 & 86.9 \\
\textit{Z-Image raster} & 6B & 97.1 [94, 99] & 96.6 [93, 98] & 0.305 & -- & -- & -- \\
\midrule
\multicolumn{8}{@{}l}{\emph{MMSVG-Bench}} \\
\textbf{DreamDraw v40 (ours)} & 420M & 45.0 [40, 51] & 32.0 [27, 38] & 0.298 & 4.3 & 70 & 79.9 \\
v37-LE (parent of v40) & 420M & 41.7 [36, 47] & 27.3 [23, 33] & 0.297 & 6.0 & 72 & 82.1 \\
v37-LE without framing & 420M & 41.3 [36, 47] & 28.0 [23, 33] & 0.298 & 6.3 & 72 & 81.5 \\
v33c-L & 420M & 35.0 [30, 41] & 17.3 [14, 22] & 0.291 & 6.7 & 72 & 80.7 \\
v32c-L (clean base) & 420M & 35.0 [30, 41] & 17.3 [14, 22] & 0.290 & 5.0 & 72 & 80.7 \\
v11-M & 55M & 18.7 [15, 24] & 4.0 [2, 7] & 0.286 & 7.0 & 33 & 34.7 \\
SketchFlow & 140M & 20.0 [16, 25] & 5.3 [3, 8] & 0.292 & 22.0 & 65 & 7.3 \\
OmniSVG1.1-8B & 8.6B & 17.0 [13, 22] & 14.7 [11, 19] & 0.241 & 2.7 & 7 & 0.6 \\
OmniSVG1.1-4B & 3.8B & 13.0 [10, 17] & 11.3 [8, 15] & 0.241 & 4.7 & 2 & 0.6 \\
Qwen2.5-7B writes SVG & 7.6B & 5.0 [3, 8] & 2.7 [1, 5] & 0.242 & 1.4 & 7 & 0.3 \\
\textit{Z-Image + our vectorizer} & 6B & 81.0 [76, 85] & 70.3 [65, 75] & 0.313 & 3.7 & 136 & 81.2 \\
\textit{Z-Image raster} & 6B & 91.3 [88, 94] & 90.3 [86, 93] & 0.312 & -- & -- & -- \\
    \bottomrule
  \end{tabular}
\end{table}

\section{Blind study: details and all pairs}
\label{sec:suppcrowd}

Ten of the twelve raters used a phone and two a computer; two reported a background in design; the median answer took 2.2\,s. The attention checks paired a drawing that the
VLM judge had found clear with the same system's drawing of another prompt. The excluded rater chose no wrong drawing in the failed checks but answered \emph{same} or
\emph{neither}; counting only wrong drawings as failures keeps all thirteen raters and moves the share of a set by at most 0.8 points, as does keeping only the nine
complete raters. Over all four answers agreement was low (Krippendorff's $\alpha=.35$), because raters differed in how often they used \emph{same} and \emph{neither}.
Fig.~\ref{fig:crowdpairs} shows every pair.

\begin{figure}[H]
  \centering
  \includegraphics[width=.97\linewidth,page=1]{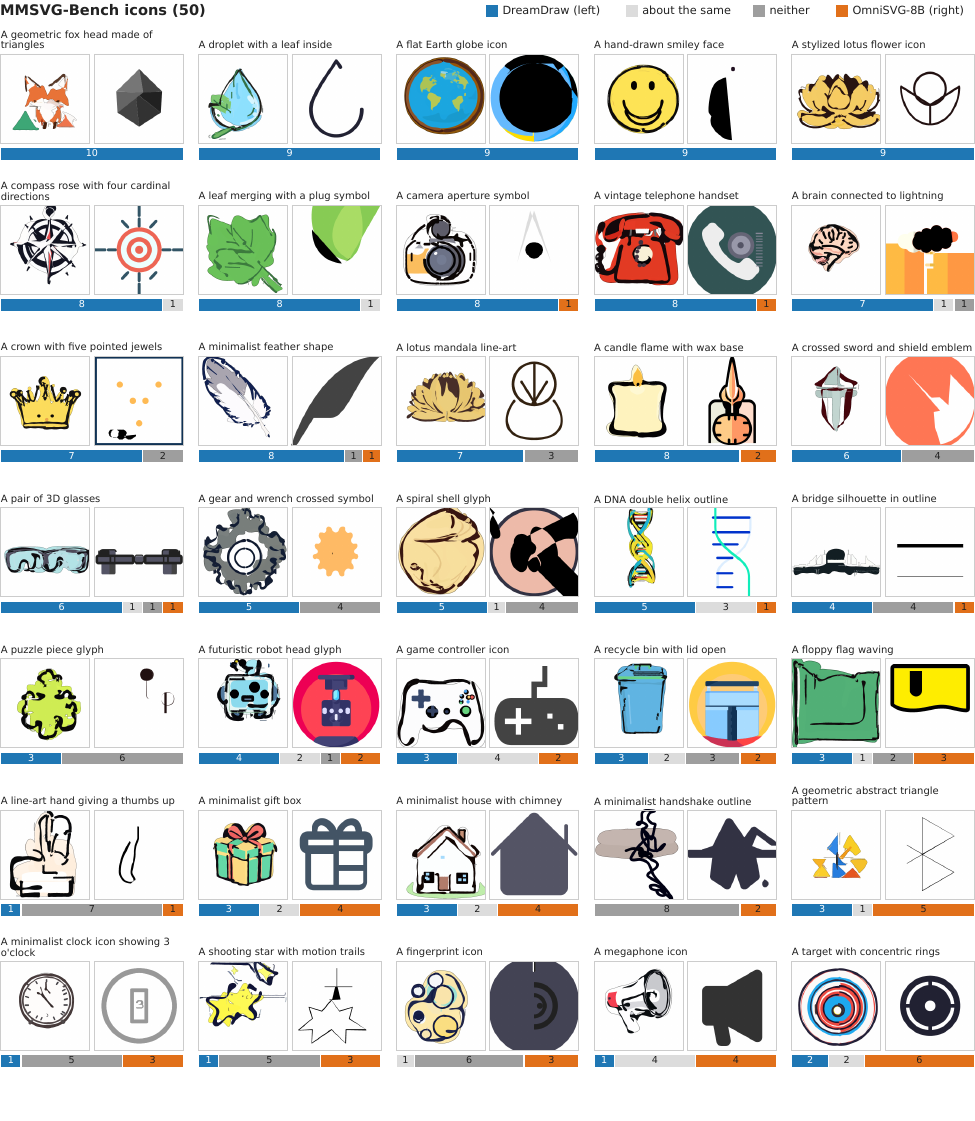}
  \caption{All 200 pairs of the blind study of Sec.~\ref{sec:crowd} with their votes. In every pair the left drawing is DreamDraw v40 and the right one OmniSVG-8B; the raters saw them in random order without names. The bar gives the number of raters (9--11 per pair) who preferred ours (blue), found both about the same (light grey), accepted neither (dark grey) or preferred OmniSVG's (orange). Within each prompt set the pairs run from the clearest preference for ours to the clearest preference for OmniSVG-8B; none is left out. Prompts: MMSVG-Bench~\citep{yang2025omnisvg}, PartiPrompts~\citep{yu2022parti} and the COCO class names~\citep{lin2014coco}.}
  \label{fig:crowdpairs}
\end{figure}

\begin{figure}[p]
  \ContinuedFloat
  \centering
  \includegraphics[width=\linewidth,page=2]{crowd_pairs.pdf}
  \caption[]{(continued)}
\end{figure}

\begin{figure}[p]
  \ContinuedFloat
  \centering
  \includegraphics[width=\linewidth,page=3]{crowd_pairs.pdf}
  \caption[]{(continued)}
\end{figure}

\begin{figure}[p]
  \ContinuedFloat
  \centering
  \includegraphics[width=\linewidth,page=4]{crowd_pairs.pdf}
  \caption[]{(continued)}
\end{figure}

\begin{figure}[p]
  \ContinuedFloat
  \centering
  \includegraphics[width=\linewidth,page=5]{crowd_pairs.pdf}
  \caption[]{(continued)}
\end{figure}

\begin{figure}[p]
  \ContinuedFloat
  \centering
  \includegraphics[width=\linewidth,page=6]{crowd_pairs.pdf}
  \caption[]{(continued)}
\end{figure}

\end{document}